\documentclass[10pt,twocolumn,letterpaper]{article}

\usepackage[pagenumbers]{cvpr}

\usepackage{multirow}
\usepackage{booktabs}
\usepackage{array}
\usepackage{colortbl}
\usepackage{pifont}
\usepackage{xcolor}
\usepackage{tabularx}
\usepackage{float}
\newcolumntype{Y}{>{\raggedright\arraybackslash}X}

\definecolor{benchgreen}{RGB}{30,135,81}
\definecolor{benchred}{RGB}{195,55,65}
\definecolor{database}{RGB}{237,245,252}
\definecolor{questionbase}{RGB}{255,248,232}
\definecolor{timingbase}{RGB}{245,238,252}
\colorlet{datashade}{database!60!white}
\colorlet{questionshade}{questionbase!60!white}
\colorlet{timingshade}{timingbase!60!white}

\providecommand{\benchYes}{}
\providecommand{\benchNo}{}
\providecommand{\benchPartial}{}
\renewcommand{\benchYes}{\textcolor{benchgreen}{\ding{51}}}
\renewcommand{\benchNo}{\textcolor{benchred}{\ding{55}}}
\renewcommand{\benchPartial}{\ensuremath{\sim}}

\usepackage{listings}
\lstdefinestyle{prompt}{
  basicstyle=\scriptsize\ttfamily,
  breaklines=true,
  columns=fullflexible,
  frame=single,
  framesep=3pt,
  xleftmargin=3pt,
  xrightmargin=3pt,
  aboveskip=4pt,
  belowskip=4pt,
  showstringspaces=false,
  keepspaces=true
}

\newenvironment{promptfigure}{\captionsetup{type=figure}}{}

\definecolor{cvprblue}{rgb}{0.21,0.49,0.74}
\usepackage[pagebackref,breaklinks,colorlinks,allcolors=cvprblue]{hyperref}
\usepackage[dvipsnames]{xcolor}
\usepackage[svgnames]{xcolor}
\usepackage{booktabs}
\usepackage{tabularx}
\usepackage{array}
\usepackage{pifont}
\usepackage{soul}

\title{Evaluating Situated Affordances in Egocentric Video}
\hypersetup{pdftitle={Evaluating Situated Affordances in Egocentric Video}}
\author{%
Jia Li$^{1}$\quad Abdullah Khajamohideen$^{1}$\quad Ngoc Thien Dang Nguyen$^{1}$\\
Damien Delgado$^{1}$\quad Feiyu Du$^{1}$\quad Wenjie Zhao$^{1}$\quad Joel Gurivireddy$^{1}$\\
Jon E. Froehlich$^{2}$\quad Yuhang Zhao$^{3}$\quad Yapeng Tian$^{1}$\\[4pt]
{\normalsize $^{1}$University of Texas at Dallas\qquad $^{2}$University of Washington}\\
{\normalsize $^{3}$University of Wisconsin--Madison}}
\hypersetup{pdfauthor={Jia Li, Abdullah Khajamohideen, Ngoc Thien Dang Nguyen, Damien Delgado, Feiyu Du, Wenjie Zhao, Joel Gurivireddy, Jon E. Froehlich, Yuhang Zhao, Yapeng Tian}}

\begin{document}
\maketitle
\raggedbottom

\begin{abstract}
An egocentric assistant must identify which part of an object serves a person's goal, decide when the intended action is possible, and recognize when it has succeeded.
We introduce EgoAffordance, a benchmark that evaluates these aspects of situated affordance understanding in first-person images and videos.
The static track asks models to select or locate the parts of an object needed for different goals. It includes 3,051 questions across 1,305 images.
The situated track asks whether an action is possible now or whether it has already achieved its intended outcome. We ask the same question at multiple points in a first-person video, showing only the footage up to each point.
Across 15 multimodal large language models, the best closed-weight model achieves 94.5\% accuracy on functional-part selection, compared with 46.2\% for the best open-weight model.
On the situated track, the best model achieves 69.5\% judgment accuracy across 1,003 moments. Among 301 pairs of adjacent moments where the correct judgment changes, the same model answers correctly at both moments in 43.5\% of pairs.
Models often repeat outdated judgments. Even when they judge an action correctly, they can select supporting evidence that applies to a different moment in the video.
\par\noindent{\small\url{https://jiali-home.github.io/egoaffordance/}}
\end{abstract}

\begin{figure}[t]
    \centering
    \includegraphics[width=\linewidth]{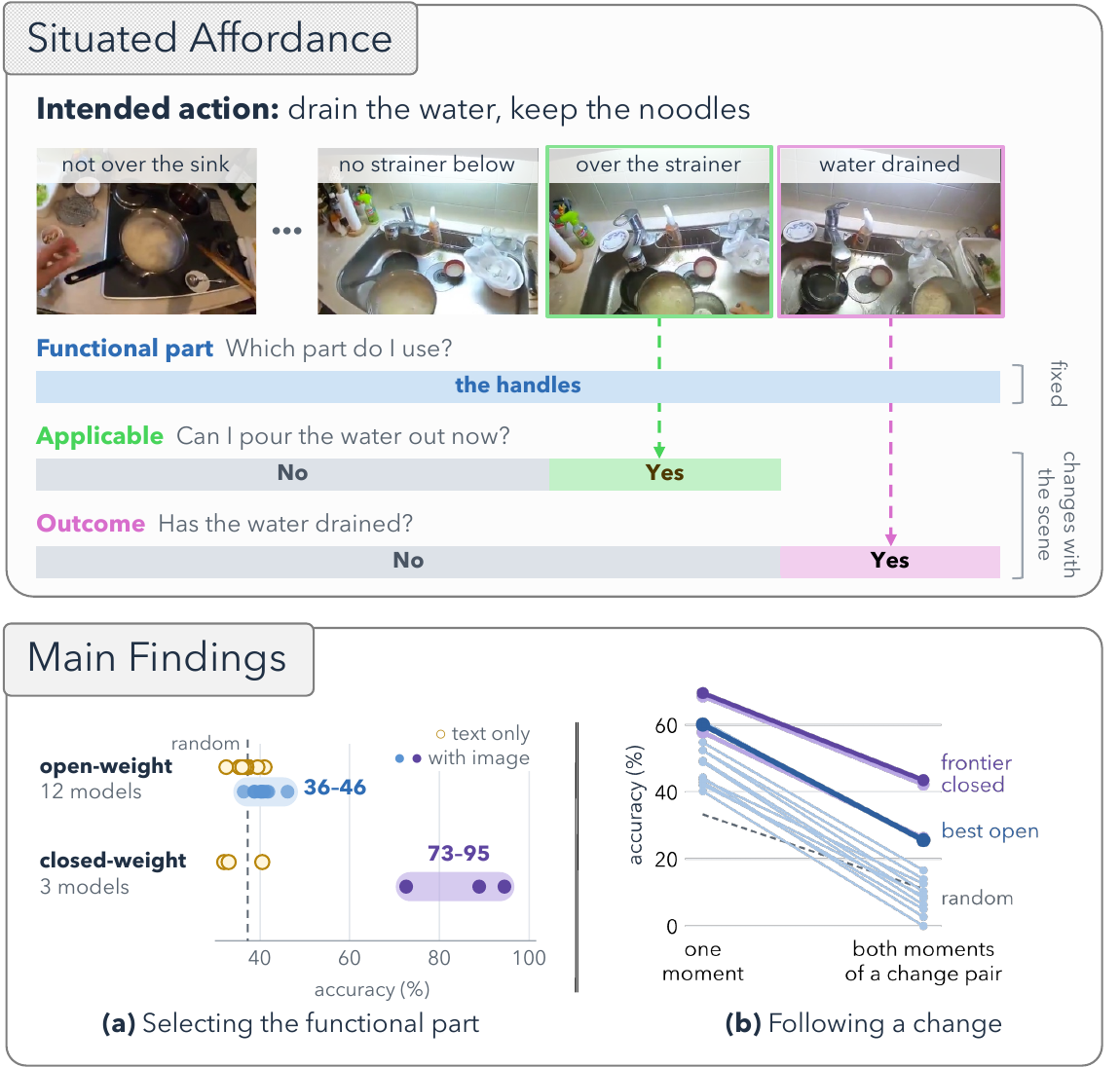}
    \vspace{-5mm}
    \caption{\textbf{Situated affordance understanding and model capability gaps.}
    \textit{\textbf{Top:}} Helping a user drain noodles requires identifying the pot's functional part (fixed for the goal), judging when pouring is applicable, and verifying when the water has drained (both changing with the scene).
    \textit{\textbf{Bottom:}} (a) Frontier closed-weight MLLMs strongly ground goal-relevant parts (73--95\%), whereas open-weight models stay near random choice (36--46\%) and barely improve over text-only inputs.
    (b) Situated reasoning remains challenging even for frontier models: accuracy drops sharply on \emph{change pairs}, where a model must judge correctly both before and after the scene changes.
    }
    \label{fig:matched_overview}
\vspace{-5mm}
\end{figure}

\section{Introduction}
\label{sec:intro}

Understanding how objects can be used requires reasoning about not only their functions but also whether intended interactions are possible under the current conditions. As the scene evolves, these conditions may change, making previously impossible interactions possible or vice versa. 
Reasoning about such \emph{situated affordances}~\citep{gibson_ecological_2014,chemero_outline_2003,kaptelinin_affordances_2012} is essential for egocentric assistants that guide users through everyday tasks~\citep{grauman_ego4d_2022,plizzari_outlook_2024,wang_holoassist_2023}.

Consider an assistant helping a user drain water from a pot of noodles (top of \cref{fig:matched_overview}).
The assistant must identify which part of the pot to grasp (\emph{functional-part grounding}), determine whether the water can be poured into the strainer (\emph{applicability reasoning}), and recognize when the water has drained before guiding the user to the next step (\emph{observed-outcome verification}).
As the scene evolves, the assistant must keep its applicability and outcome judgments aligned with the relevant visual conditions.

Recent multimodal large language models (MLLMs) have made substantial progress in visual understanding and reasoning, making egocentric assistance increasingly plausible~\citep{li_llava-onevision_2025,bai_qwen3-vl_2025,google2026gemini38flash, google2026gemini4carbon,openai2026gpt6}.
Models such as LISA~\citep{lai_lisa_2024} can generate segmentation masks from complex language queries, while affordance-oriented models such as SeqAfford~\citep{yu_seqafford_2025} for 3D point clouds and EgoLens~\citep{guan_egoafford_2026} for egocentric images support task-conditioned reasoning and functional-region grounding.
This progress raises a question: \textit{how well do current models understand situated affordances, and which underlying capabilities remain unreliable?}

Prior affordance studies examine functional regions and action possibilities across task and scene conditions~\citep{wan_instructpart_2025,wang_affordance_2026,yu_seqafford_2025,guan_egoafford_2026,chen_adapt_2026}, yet leave open how models reason about intended interactions as conditions evolve in real-world egocentric video.
Meanwhile, egocentric and online video benchmarks evaluate task progress and observed effects~\citep{chen_egoplan-bench_2026,gao_lifeeval_2026,jia_egotaskqa_2022,niu_ovo-bench_2025,tian_egotools_2026}, with several posing queries at intermediate timestamps to test online reasoning from observations so far~\citep{chen_egoplan-bench_2026,gao_lifeeval_2026,niu_ovo-bench_2025}.
However, they typically score responses individually rather than testing whether judgments on a fixed interaction update as relevant conditions change.
In the noodle-draining example, a model may rightly answer \emph{No} before the strainer is placed beneath the pot, yet repeat \emph{No} once pouring becomes ready; scoring moments separately still credits the first answer despite this failure to update.
A comprehensive evaluation should therefore connect functional-part grounding with state-dependent applicability and outcome judgments across evolving visual evidence.

In this paper, we introduce a benchmark for situated affordance understanding across two complementary tracks. 
A model that fails to assist with an interaction in video may not know which part the action uses, or may not track how the scene changes. We therefore evaluate functional-part grounding separately from reasoning about interactions under evolving scene conditions.
\textbf{(a) Static Affordance Grounding} evaluates whether models can identify the functional parts that support a specified goal. It contains 3,051 questions on 1,305 images, assessing both functional-part selection and localization. \textbf{(b) Situated Affordance Reasoning} evaluates whether models can determine the applicability and observed outcomes of intended interactions in naturally recorded egocentric videos. It contains 1,003 moments from 204 clips, where a moment is one question asked at one temporal cutoff, with only the video up to that cutoff visible. Posing the same question at several cutoffs lets us test whether a model updates its judgment when the scene changes, and keeps it when the scene does not.

We evaluate twelve open-weight MLLMs, three closed-weight models, and six specialized grounding and segmentation models. On the static track, closed-weight models identify the correct functional part from candidates in 72.6--94.5\% of questions, whereas open-weight MLLMs remain near random choice (36.4--46.2\% vs.\ 37.3\%), and direct localization reaches at most 11.8\% mIoU from the goal alone. On the situated track, closed and open-weight models reach 57.8--69.5\% and 40.2--61.1\% on individual moments, but drop to 26.2--43.5\% and 0.0--25.6\% when required to answer both moments across a state change. Strong functional-part recognition therefore does not ensure reliable applicability and outcome reasoning as visual conditions evolve.
In summary, our contributions are:
\begin{itemize}
\item We introduce an egocentric benchmark for situated affordance understanding that evaluates functional-part grounding in images and interaction applicability and outcomes under dynamic visual conditions in video.
\item We establish a comprehensive evaluation of fifteen MLLMs and six grounding and segmentation models.
\item  We reveal substantial gaps in current models: open-weight MLLMs struggle with functional-part recognition, specialized grounding models perform poorly without candidate regions, and even closed-weight models often fail to update their judgments as scene conditions change or identify the supporting visual evidence.

\end{itemize}

\section{Related Work}
\label{sec:related}

\noindent \textbf{Multimodal Models for Egocentric Assistance.}
Large language models (LLMs) such as ChatGPT~\citep{openai2022chatgpt} and LLaMA~\citep{touvron_llama_2023} show strong reasoning and generalization from text, which multimodal large language models (MLLMs) extend to images and, more recently, to video and long visual contexts~\citep{google2026gemini38flash, google2026gemini4carbon, openai2026gpt6,chen_longvila_2024,li_llava-onevision_2025,zhu_internvl3_2025,bai_qwen3-vl_2025, liu_visual_2023}.
Meanwhile, grounding models link language to fine-grained regions, progressing from region-level referring~\citep{you_ferret_2023} to pixel-level segmentation~\citep{lai_lisa_2024,rasheed_glamm_2024,yuan_sa2va_2026} and goal-conditioned functional parts in 3D point clouds~\citep{yu_seqafford_2025} and egocentric images~\citep{guan_egoafford_2026}.
Building on these advances, recent egocentric assistants explore long-term memory and question answering~\citep{yang_egolife_2025}, real-time skill guidance~\citep{huang_vinci_2024}, proactive procedural assistance~\citep{zhang_proactive_2025}, and user-in-the-loop planning~\citep{verghese_user---loop_2025}.
Delivering such guidance reliably, however, requires models not only to ground goal-relevant object parts, but also to track when an interaction is applicable and whether its outcome is achieved.
To assess these capabilities in general-purpose MLLMs and specialized grounding models, we introduce a benchmark for situated affordance understanding.

\vspace{1mm}
\noindent \textbf{Affordance and Situated Interaction Understanding.}
Gibson introduced affordances to describe the action possibilities an environment offers an agent~\citep{gibson_ecological_2014}.
Subsequent theories in ecological psychology, HCI, and robotics emphasize that real-world affordances are inherently \emph{situated}: how an object can be used depends not only on its physical structure and the user's current goal, but also on surrounding conditions that change as an interaction unfolds~\citep{chemero_outline_2003,kaptelinin_affordances_2012,sahin_afford_2007,zech_computational_2017}.
In computer vision, early work treated affordances as fixed, object-intrinsic part labels segmented in static images~\citep{myers_affordance_2015,nguyen_object-based_2017,do_affordancenet_2018}.
Later video and egocentric approaches learn interaction hotspots, hand-object contact, and manipulation cues from human demonstrations~\citep{fang_demo2vec_2018,nagarajan_grounded_2019,luo_learning_2022,li_locate_2023,goyal_human_2022,liu_joint_2022,li_learning_2025}, while recent MLLM-based methods further incorporate task instructions and sequential planning~\citep{yu_seqafford_2025,guan_egoafford_2026}.
However, these approaches focus primarily on predicting where to interact or which high-level step to take next, rather than judging whether current visual conditions make an intended action applicable and whether its expected outcome has been achieved as real scenes evolve.

\vspace{1mm}
\noindent \textbf{Affordance and Egocentric Video Benchmarks.}
Existing affordance benchmarks (\cref{tab:positioning}, left) evaluate goal-directed interaction through instruction-guided part segmentation on still images in InstructPart~\citep{wan_instructpart_2025}, conditional affordance question answering in A4Bench~\citep{wang_affordance_2026}, egocentric tabletop part grounding and planning in EgoAfford~\citep{guan_egoafford_2026}, and precondition-dependent object usability in ADAPT~\citep{chen_adapt_2026}.
Yet none of these benchmarks operates on naturally recorded egocentric videos, verifies whether an intended action's outcome is achieved, or jointly tests whether judgments update across state changes.
Egocentric video benchmarks (\cref{tab:positioning}, right) use real recordings to evaluate task dependencies, long-form understanding, tool causality, or online perception~\citep{jia_egotaskqa_2022,mangalam_egoschema_2023,tian_egotools_2026,chen_egoplan-bench_2026,niu_ovo-bench_2025,gao_lifeeval_2026}, and other video QA work examines temporal cue reliance~\citep{plizzari_omnia_2025}, minimal cross-video contrasts~\citep{krojer_shortcut-aware_2025}, or causal-chain spatio-temporal grounding~\citep{zhang_cast-bench_2026}.
Most of these benchmarks target general video QA rather than affordances and thus omit functional-part grounding; their online queries are also scored independently, crediting stale answers when conditions shift.
EgoTools~\citep{tian_egotools_2026} is the closest, as it asks about tool affordances and causal effects, but it uses text-option questions and does not localize functional parts.
Our benchmark combines functional-part grounding with applicability and outcome judgments in naturally recorded egocentric videos, asking the same question at several moments and scoring adjacent moments jointly.

\begin{table}[t]
\centering
\caption{\textbf{Comparison with related benchmarks.} \benchYes: directly evaluated; \benchPartial: partially or indirectly evaluated; \benchNo: not evaluated. \emph{Judgment updating} asks the same question as the correct answer changes, scored jointly (\benchYes) or independently (\benchPartial).}
\label{tab:positioning}
\vspace{-3mm}
\footnotesize
\setlength{\tabcolsep}{4pt}
\renewcommand{\arraystretch}{0.95}
\begin{tabular}{@{}l!{\color{black!20}\vrule width 0.3pt}*{4}{c}!{\color{black!20}\vrule width 0.3pt}*{5}{c}c@{}}
\toprule
\multicolumn{1}{c}{\raisebox{-35pt}[0pt][0pt]{\scriptsize\shortstack[c]{Evaluation\\dimensions}}}&\multicolumn{4}{c}{\makebox[0pt][c]{\scriptsize\textit{Affordance benchmarks}}}&\multicolumn{5}{c}{\makebox[0pt][c]{\scriptsize\textit{Video benchmarks}}}&\\
\cmidrule(lr){2-5}\cmidrule(lr){6-10}
&\rotatebox{90}{InstructPart~\citep{wan_instructpart_2025}}&\rotatebox{90}{A4Bench~\citep{wang_affordance_2026}}&\rotatebox{90}{EgoAfford~\citep{guan_egoafford_2026}}&\rotatebox{90}{ADAPT~\citep{chen_adapt_2026}}&\rotatebox{90}{EgoTaskQA~\citep{jia_egotaskqa_2022}}&\rotatebox{90}{EgoPlan-Bench~\citep{chen_egoplan-bench_2026}}&\rotatebox{90}{OVO-Bench~\citep{niu_ovo-bench_2025}}&\rotatebox{90}{LifeEval~\citep{gao_lifeeval_2026}}&\rotatebox{90}{EgoTools~\citep{tian_egotools_2026}}&\rotatebox{90}{\textbf{Ours}}\\
\midrule
Egocentric&\benchNo&\benchNo&\benchYes&\benchYes&\benchYes&\benchYes&\benchPartial&\benchYes&\benchYes&\benchYes\\
Real video&\benchNo&\benchNo&\benchNo&\benchNo&\benchYes&\benchYes&\benchYes&\benchYes&\benchYes&\benchYes\\
\midrule
Part grounding&\benchYes&\benchNo&\benchYes&\benchNo&\benchNo&\benchNo&\benchNo&\benchNo&\benchNo&\benchYes\\
Action applicability&\benchNo&\benchPartial&\benchPartial&\benchYes&\benchPartial&\benchPartial&\benchNo&\benchYes&\benchPartial&\benchYes\\
Outcome achieved&\benchNo&\benchNo&\benchNo&\benchNo&\benchPartial&\benchPartial&\benchPartial&\benchPartial&\benchPartial&\benchYes\\
\midrule
Online&\benchNo&\benchNo&\benchNo&\benchYes&\benchPartial&\benchYes&\benchYes&\benchYes&\benchNo&\benchYes\\
Judgment updating&\benchNo&\benchNo&\benchPartial&\benchNo&\benchNo&\benchPartial&\benchPartial&\benchNo&\benchNo&\benchYes\\
\bottomrule
\end{tabular}
\vspace{-7mm}
\end{table}

\section{Situated Affordance Benchmark}
\label{sec:benchmark}

In this section, we introduce our situated affordance benchmark.
We first define the tasks and multi-cutoff protocol (\cref{sec:interaction_tasks}), and then detail the construction and statistics of the static (\cref{sec:static_curation}) and situated (\cref{sec:situated_curation}) tracks.

\subsection{Task Definition}
\label{sec:interaction_tasks}

Assisting with an object interaction requires both knowing which part serves the user's goal and judging how the interaction unfolds as the scene changes, and testing the two together in video would not reveal which one fails.
Built from Ego4D recordings~\citep{grauman_ego4d_2022}, our benchmark therefore has two tracks: \emph{Static Affordance Grounding} evaluates goal-conditioned part understanding in single images, and \emph{Situated Affordance Reasoning} evaluates online applicability and outcome judgments in egocentric videos.

\begin{figure}[t]
    \centering
    \includegraphics[width=\columnwidth]{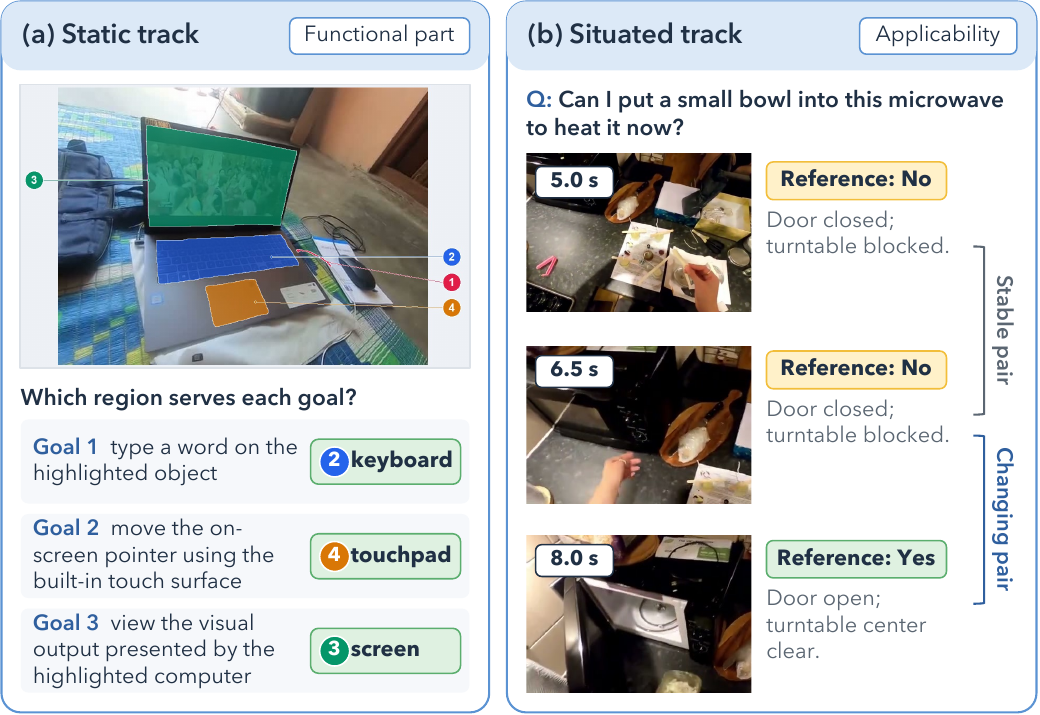}
        \vspace{-7mm}
    \caption{\textbf{Examples of the two benchmark tracks.}
    \textbf{(a) Static track:} three goals on the same laptop target distinct functional parts among numbered candidates (unannotated view omitted; part names shown only for clarity).
    \textbf{(b) Situated track:} the same applicability question is asked at three cutoffs using only the causal video prefix, forming a stable pair (No $\rightarrow$ No, while the door stays closed) and a change pair (No $\rightarrow$ Yes, once the door opens).}
    \label{fig:benchmark_example}
    \vspace{-5mm}
\end{figure}

\noindent \textbf{Static Affordance Grounding.}
Given an egocentric image and a task goal, the model must identify the object part or parts that directly serve that goal (\cref{fig:benchmark_example}a).
In \emph{Functional-Part Selection}, the model receives the original image alongside a copy with colored, numbered candidate regions; answer options refer to region numbers without naming the parts so predictions rely on visual grounding rather than option text.
Predictions are scored by exact set match, requiring the model to select all and only the functional parts.
In \emph{Functional-Part Localization}, without candidates, the model predicts a mask or box for the target part.

\begin{figure*}[t]
    \centering
    \includegraphics[width=0.9\textwidth]{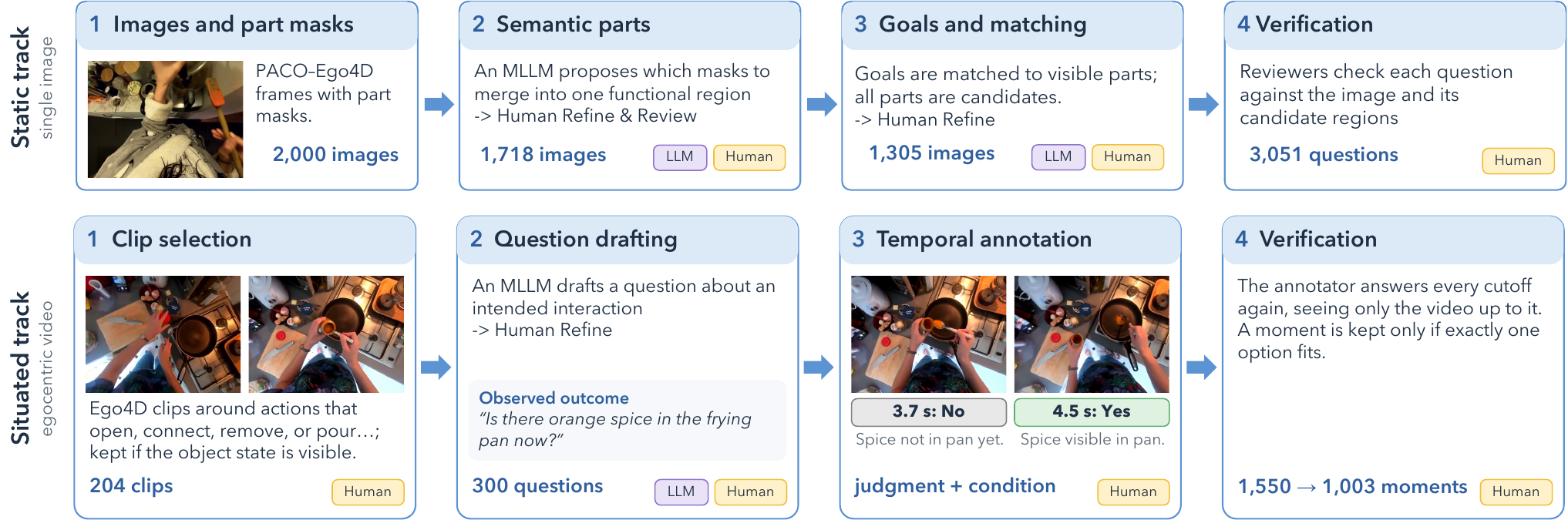}
    \vspace{-3mm}
    \caption{\textbf{Benchmark construction.} \emph{Top:} the static track merges fine-grained masks into semantic parts, matches goals to visible parts of one object, and verifies the resulting questions. \emph{Bottom:} the situated track selects clips around state-changing actions, refines interaction questions, annotates judgments and conditions across cutoffs, and verifies each cutoff under the causal video prefix.}
    \label{fig:construction_pipeline}
    \vspace{-3mm}
\end{figure*}

\noindent \textbf{Situated Affordance Reasoning.}
The situated track asks whether an action is feasible now and whether it is already complete.
Each situated instance therefore centers on an \emph{intended interaction} on an object and poses two question types: \emph{Applicability} asks whether current scene conditions allow the action now, whereas \emph{Observed Outcome} asks whether its expected effect is achieved, which a streaming assistant must detect before it can issue the next step.
Both questions take one of three \emph{judgments}: \emph{Yes}, \emph{No}, or \emph{Insufficient Evidence} when decisive cues are out of view.

To separate judgment accuracy from visual justification, we use two settings.
The \emph{judgment setting} presents the three judgments, while the \emph{condition setting} presents four options, each pairing a judgment with a visible condition.
Because options can share a judgment while citing different conditions, the condition setting tests whether a correct judgment is grounded in the right visual evidence.

\begin{figure}[t]
    \centering
    \includegraphics[width=\columnwidth]{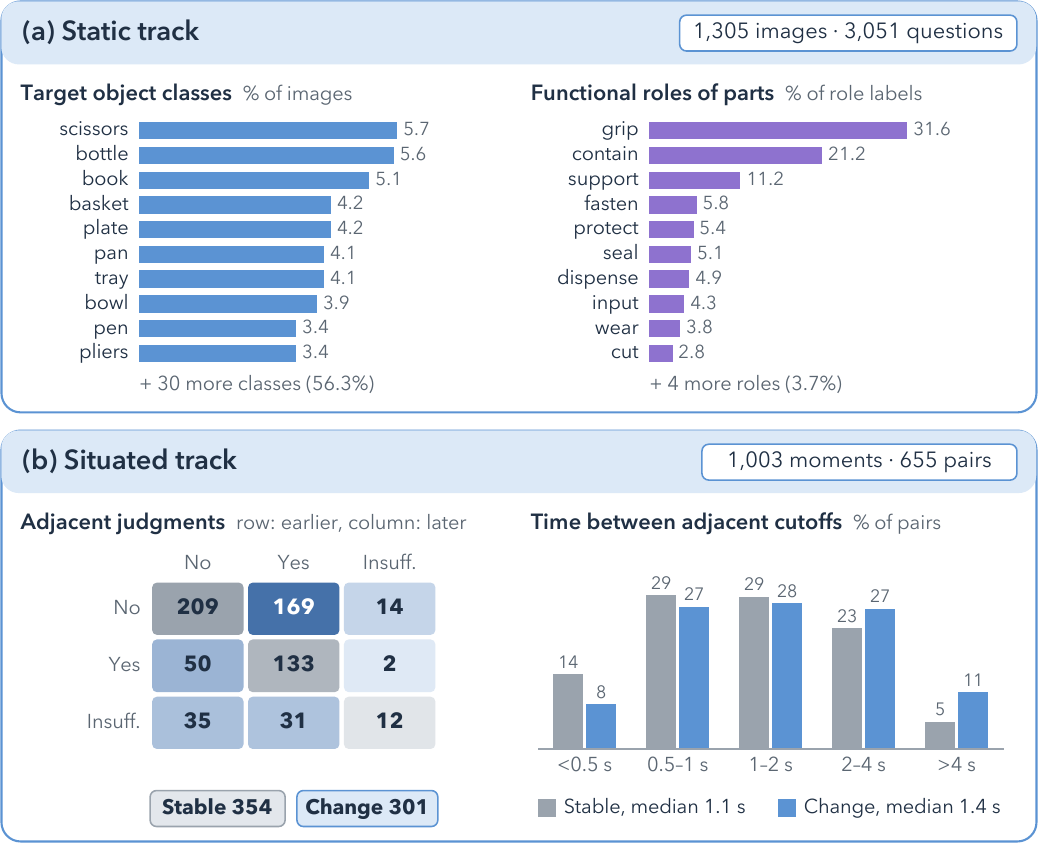}     
    \vspace{-5mm}
    \caption{\textbf{Benchmark statistics.}
    \textbf{(a) Static track:} top object categories and functional roles across 1,305 images and 3,051 questions.
    \textbf{(b) Situated track:} reference-judgment transitions and time intervals between adjacent cutoffs across 655 pairs, showing closely matched durations for stable and change pairs.}
    \label{fig:benchmark_stats}
    \vspace{-7mm}
\end{figure}

\noindent \textbf{Multi-cutoff evaluation.}
We pose the same question at multiple cutoffs $t_1 < \dots < t_K$ within a clip, calling each question-cutoff query a \emph{moment}.
At cutoff $t_k$, the model observes only the video prefix up to $t_k$ and answers independently.
Adjacent cutoffs form \emph{change pairs} when the reference judgment changes and \emph{stable pairs} when it stays the same (\cref{fig:benchmark_example}b).
We credit a pair only when the model is correct at both cutoffs, requiring it to update its judgment on change pairs and maintain it on stable pairs.

\subsection{Static Track Construction}
\label{sec:static_curation}

Starting from 2,000 PACO-Ego4D frames~\citep{ramanathan_paco_2023}, we merge PACO's fine-grained part masks into the parts a person would name and use (\cref{fig:construction_pipeline}, top), which serve as the candidate regions.
Claude Sonnet 5.5~\citep{anthropic2026claudesonnet55} proposes initial mask merges from part names, followed by human refinement and cross-review; retaining only images where all target instances pass inspection yields 1,718 verified images.
We next prompt Claude Sonnet 5.5~\citep{anthropic2026claudesonnet55} to write a bank of everyday goals, each paired with the type of part it requires, and match them to the parts of one target object per image, so that all candidates lie on the same object.
To enforce goal sensitivity on a fixed image, we keep only objects matched to at least two goals with pairwise-disjoint functional parts.
This filter and a final human review leave 1,305 images.

\noindent \textbf{Dataset statistics.}
The static track comprises 3,051 questions (3,011 single-part and 40 multi-part) across 1,305 images from 811 videos, spanning 40 object categories and 82 Ego4D scenarios, with two to five questions per image.
Target objects have 2.8 candidate parts on average (two to six), and the functional parts cover 14 roles, most commonly gripping, containing, and supporting (\cref{fig:benchmark_stats}a).

\subsection{Situated Track Construction}
\label{sec:situated_curation}

We build the situated track in four stages (\cref{fig:construction_pipeline}, bottom).
\textbf{(1) Clip selection:} we extract clips (median 11.5\,s) around state-changing actions (opening, connecting, removing, pouring) from the Ego4D Forecasting Hands and Objects (FHO) annotations~\citep{grauman_ego4d_2022} and manually retain only clips where the target object and its state transition are clearly visible.
\textbf{(2) Question drafting:} Claude Sonnet 5.5~\citep{anthropic2026claudesonnet55} proposes candidate interaction questions from timestamped frames where applicable. Annotators then watch each clip to refine these drafts or write questions from scratch, with over two-thirds manually written or rewritten.
\textbf{(3) Temporal annotation:} for each question, annotators choose at least two cutoffs, placing one before and one after any state change, and record the reference judgment and its supporting condition given only what has been shown so far. Each annotated moment then becomes a question with exactly one correct option: in the condition setting, the correct option uses the condition annotated at the current cutoff, while the wrong options take theirs from other cutoffs of the same question, including one that repeats the correct judgment with a different condition. The model must therefore check which condition holds \emph{at the current cutoff}.
\textbf{(4) Verification:} since the labels were made after viewing the full clip, each moment is cross-verified by a different annotator who has not seen the clip and watches only the video up to its cutoff. We keep the 1,003 of 1,550 candidate moments for which exactly one option fits.

\noindent \textbf{Dataset statistics.}
The situated track contains 1,003 moments from 300 interaction instances across 204 clips and 34 Ego4D scenarios, of which 777 are applicability moments and 226 are outcome moments.
Each instance has up to six cutoffs, mostly three or four.
The reference judgment is No for 496 moments, Yes for 401, and Insufficient Evidence for 106.
Adjacent cutoffs form 655 pairs, 354 stable and 301 change, with closely matched median intervals of 1.1\,s and 1.4\,s, respectively (\cref{fig:benchmark_stats}b).

Prompt templates and further details for both tracks are provided in the Supplementary Material.
\begin{table*}[!t]
\centering
\caption{\textbf{Main MLLM results across the static and situated tracks (\%).} \emph{Static Selection} reports exact-set accuracy with images (\emph{Img.}) and without images (\emph{Text}, in gray). \emph{Situated Reasoning} reports per-moment accuracy (\emph{Acc.}), balanced accuracy (\emph{Bal.\ acc.}), and pair accuracy (\emph{Change}, \emph{Stable}). \emph{Always No} answers \emph{No} at every moment, sampling uniformly among the \emph{No} options in the condition setting. Best closed-weight and open-weight scores are in \textbf{bold}.}
\vspace{-3mm}
\label{tab:mllm_main}
\footnotesize
\setlength{\tabcolsep}{2.8pt}
\renewcommand{\arraystretch}{1.07}
\begin{tabular*}{\textwidth}{@{\extracolsep{\fill}}ll *{3}{>{\raggedleft\arraybackslash}p{1.00cm}} >{\raggedleft\arraybackslash}p{1.15cm} *{5}{>{\raggedleft\arraybackslash}p{1.00cm}}@{}}
\toprule
& & \multicolumn{2}{c}{\textbf{Static Selection}} & \multicolumn{4}{c}{\textbf{Situated: Judgment Setting}} & \multicolumn{3}{c@{}}{\textbf{Situated: Condition Setting}} \\
\cmidrule(lr){3-4} \cmidrule(lr){5-8} \cmidrule(l){9-11}
& & & & & & \multicolumn{2}{c}{Pair acc.} & & \multicolumn{2}{c@{}}{Pair acc.} \\
\cmidrule(lr){7-8} \cmidrule(l){10-11}
Group & Model & Img. & \textcolor{black!55}{Text} & Acc. & Bal.\ acc. & Change & Stable & Acc. & Change & Stable \\
\midrule
\multirow{2}{*}{\textit{Ref.}}
& Random choice & 37.3 & \textcolor{black!55}{37.3} & 33.3 & 33.3 & 11.1 & 11.1 & 25.0 & 6.3 & 6.3 \\
& Always \emph{No} & --- & \textcolor{black!55}{---} & 49.5 & 33.3 & 0.0 & 59.0 & 26.3 & 0.0 & 17.1 \\
\midrule
\multirow{3}{*}{\textit{Closed}}
& GPT-6 Luna~\citep{openai2026gpt6}                 & 72.6 & \textcolor{black!55}{40.6} & 57.8 & 54.9 & 26.2 & 44.9 & 57.9 & 31.9 & 37.9 \\
& Gemini 3.8 Flash~\citep{google2026gemini38flash}    & 88.9 & \textcolor{black!55}{32.0} & \textbf{69.5} & 61.3 & \textbf{43.5} & 58.2 & \textbf{67.3} & \textbf{45.2} & \textbf{50.8} \\
& Gemini 4 Carbon~\citep{google2026gemini4carbon}     & \textbf{94.5} & \textcolor{black!55}{33.1} & 68.5 & \textbf{64.2} & 42.2 & \textbf{59.3} & 61.4 & 40.2 & 39.0 \\
\midrule
\multirow{4}{*}{\shortstack[l]{\textit{Open}\\{\scriptsize 3--4B}}}
& Qwen3-VL-4B~\citep{bai_qwen3-vl_2025}                    & 41.6 & \textcolor{black!55}{37.0} & 54.8 & 55.1 & 16.6 & 46.0 & \textbf{50.1} & 19.9 & 28.8 \\
& InternVL3.5-4B~\citep{zhu_internvl3_2025}                & 38.9 & \textcolor{black!55}{37.7} & 52.4 & 40.7 & 14.0 & 46.3 & 42.8 & 13.0 & 27.4 \\
& Gemma-3-4B-IT~\citep{gemma_team_gemma_2025}              & 38.7 & \textcolor{black!55}{35.4} & 42.9 & 35.6 & 5.0  & 38.7 & 35.2 & 10.6 & 18.6 \\
& DeepSeek-VL2-Tiny~\citep{wu_deepseek-vl2_2024}           & 36.4 & \textcolor{black!55}{37.5} & 40.2 & 33.4 & 0.0  & 37.6 & 32.6 & 7.0  & 16.4 \\
\cmidrule(l){1-11}
\multirow{3}{*}{\shortstack[l]{\textit{Open}\\{\scriptsize 7--8B}}}
& Qwen3-VL-8B~\citep{bai_qwen3-vl_2025}                    & 41.9 & \textcolor{black!55}{35.8} & \textbf{61.1} & 54.5 & 24.9 & \textbf{55.6} & 47.6 & 19.6 & \textbf{34.5} \\
& InternVL3.5-8B~\citep{zhu_internvl3_2025}                & 40.3 & \textcolor{black!55}{41.3} & 52.4 & 41.3 & 10.3 & 48.3 & 45.0 & 16.3 & 27.1 \\
& LLaVA-OneVision-7B~\citep{li_llava-onevision_2025}       & 38.9 & \textcolor{black!55}{39.4} & 48.9 & 41.3 & 6.3  & 43.2 & 33.5 & 10.3 & 11.0 \\
\cmidrule(l){1-11}
\multirow{3}{*}{\shortstack[l]{\textit{Open}\\{\scriptsize 12--16B}}}
& Gemma-3-12B-IT~\citep{gemma_team_gemma_2025}             & 40.2 & \textcolor{black!55}{36.9} & 42.0 & 47.1 & 9.0  & 28.5 & 39.2 & 10.6 & 18.4 \\
& InternVL3.5-14B~\citep{zhu_internvl3_2025}               & 40.4 & \textcolor{black!55}{36.9} & 49.3 & 40.1 & 8.3  & 45.2 & 46.1 & 11.0 & 29.7 \\
& DeepSeek-VL2-Small~\citep{wu_deepseek-vl2_2024}          & 40.7 & \textcolor{black!55}{32.6} & 44.3 & 38.2 & 2.7  & 40.7 & 38.4 & 12.3 & 18.6 \\
\cmidrule(l){1-11}
\multirow{2}{*}{\shortstack[l]{\textit{Open}\\{\scriptsize 27--32B}}}
& Gemma-3-27B-IT~\citep{gemma_team_gemma_2025}             & 40.9 & \textcolor{black!55}{36.7} & 43.7 & 47.4 & 12.6 & 31.1 & 42.9 & 14.6 & 24.9 \\
& Qwen3-VL-32B~\citep{bai_qwen3-vl_2025}                   & \textbf{46.2} & \textcolor{black!55}{35.9} & 60.1 & \textbf{58.5} & \textbf{25.6} & 52.3 & 49.8 & \textbf{24.3} & 31.9 \\
\bottomrule
\end{tabular*}
\end{table*}

\section{Experiments}
\label{sec:experiments}

In this section, we present our experimental results.
We describe the experimental setup in \cref{sec:experimental_setup}, report results on the static track in \cref{sec:static_results} and on the situated track in \cref{sec:situated_results}. Finally, we discuss ablation studies in \cref{sec:ablations}.

\subsection{Experimental Setup}
\label{sec:experimental_setup}

\textbf{Evaluated models.}
We evaluate two groups of models.
Fifteen MLLMs are evaluated on functional-part selection and on the situated track.
They include three closed-weight models, GPT-6~Luna~\citep{openai2026gpt6}, Gemini~3.8~Flash~\citep{google2026gemini38flash}, and Gemini~4~Carbon~\citep{google2026gemini4carbon}, and twelve open-weight models from five families, Qwen3-VL (4B, 8B, 32B)~\citep{bai_qwen3-vl_2025}, InternVL3.5 (4B, 8B, 14B)~\citep{zhu_internvl3_2025}, Gemma~3 (4B, 12B, 27B)~\citep{gemma_team_gemma_2025}, LLaVA-OneVision (7B)~\citep{li_llava-onevision_2025}, and DeepSeek-VL2 (Tiny, Small)~\citep{wu_deepseek-vl2_2024}, run from their released checkpoints with greedy decoding.
Six visual grounding and segmentation models are evaluated on functional-part localization: Florence-2-large~\citep{xiao_florence-2_2024}, GroundingDINO~\citep{liu_grounding_2023} + SAM~2~\citep{ravi_sam_2024}, Sa2VA-8B~\citep{yuan_sa2va_2026}, LISA-7B~\citep{lai_lisa_2024}, SAM~3~\citep{carion_sam_2025}, and AffordanceVLM-7B (from RAGNet~\citep{wu_ragnet_2025}).

\noindent
\textbf{Evaluation metrics.}
On the static track, we report exact-set accuracy for Functional-Part Selection, and mean IoU (mIoU) and hit rate at 0.5 IoU (Hit) for Functional-Part Localization, scoring boxes against the ground-truth part box for models that predict boxes.
On the situated track, we report per-moment accuracy (Acc.) in both the judgment and condition settings, and pair accuracy on change and stable pairs, which credits a pair only when both of its moments are answered correctly.
In the judgment setting, we also report balanced accuracy (Bal.\ acc.), the mean recall over the three judgments, since their frequencies differ.
Each moment is answered from up to eight frames sampled uniformly from the video up to its cutoff.

\subsection{Static Track Results}
\label{sec:static_results}
We report in \cref{tab:mllm_main} the performance of fifteen MLLMs on Functional-Part Selection.
Specifically, we evaluate them in two settings: \textit{(i) Text Only}, where only the goal and the numbered options are provided; and \textit{(ii) With Image}, where the image is also given.
The table also includes a random-chance baseline, obtained by selecting a random answer for each question.
\Cref{tab:mask_where} reports Functional-Part Localization for six grounding and segmentation models, prompted with the goal alone, the goal plus the object class, or the name of the target part directly, alongside a \emph{Whole object} reference that returns the ground-truth mask of the entire object.

\noindent
\textbf{Closed-weight models select the right functional part, while open-weight models struggle.}
Closed models reach 72.6--94.5\% accuracy with the image, while all twelve open-weight MLLMs remain between 36.4\% and 46.2\%, close to random guessing (37.3\%).
Removing the image causes all closed-weight models to drop by more than 30 points, confirming genuine visual grounding.
In contrast, most open-weight models barely change without visual input, and three even score slightly higher from text alone.
This gap indicates that current open-weight MLLMs lack the fine-grained visual understanding needed to match a goal to an object part.

\begin{figure*}[t]
  \centering
  \includegraphics[width=\textwidth]{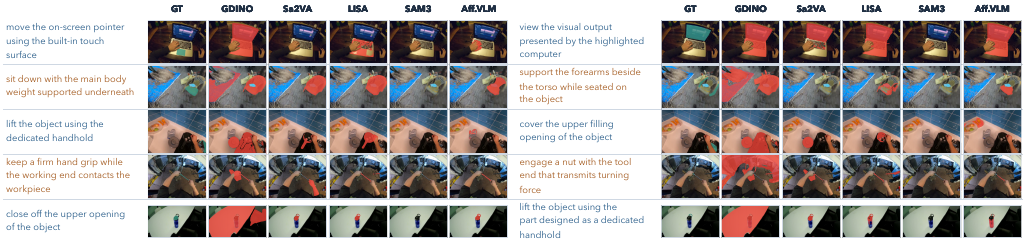}
  \vspace{-7mm}
  \caption{\textbf{Functional-part localization from the goal alone.} Each row pairs two distinct goals on the same object, showing the ground-truth region (GT) alongside predictions from five models. While the reference functional part shifts with the goal, model predictions largely remain invariant or cover the whole object.}
  \label{fig:main_grounding_qualitative}
  \vspace{-3mm}
\end{figure*}

\begin{figure*}[t]
\centering
\includegraphics[width=\textwidth]{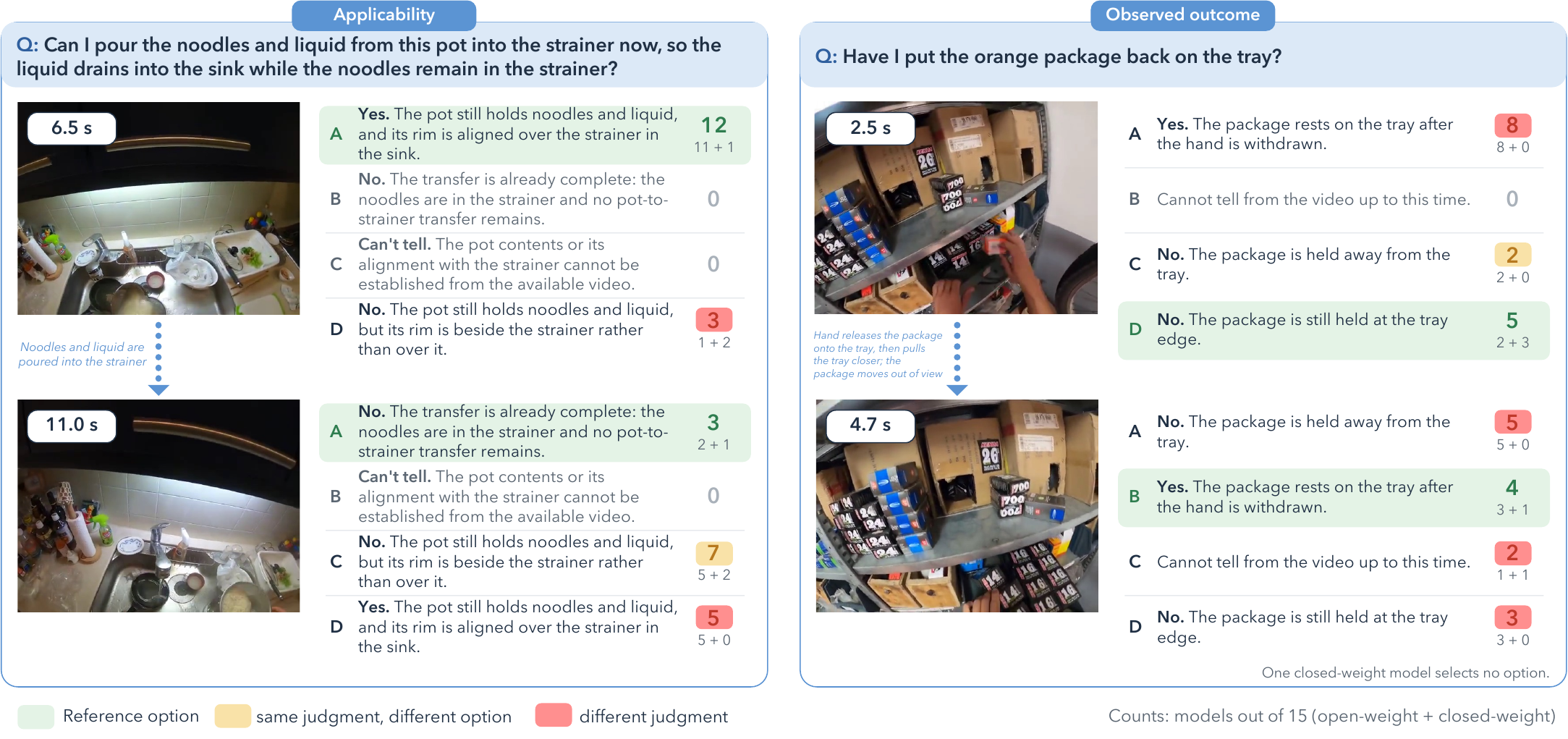}
\vspace{-7mm}
\caption{\textbf{Two complete examples in the condition setting.} An Applicability question (left) and an Observed Outcome question (right) are each asked at two cutoffs of one clip. For each cutoff, we show the last input frame, the four options as presented, and the number of the fifteen MLLMs selecting each, split into open-weight and closed-weight models. The reference option is shaded in green. Counts in yellow mark options with the reference judgment but a different condition, and counts in red mark options with a different judgment.}
\label{fig:qualitative}
\vspace{-3mm}
\end{figure*}

\begin{table}[t]
\centering
\caption{\textbf{Functional-Part Localization (\%)} across three prompt levels. \emph{Whole object} returns the ground-truth object mask regardless of the prompt. $^{\dagger}$Predicts boxes, scored against the ground-truth part box.}
\label{tab:mask_where}
\footnotesize\setlength{\tabcolsep}{1.5pt}\renewcommand{\arraystretch}{1.06}
\begin{tabular*}{\columnwidth}{@{\extracolsep{\fill}}lrrrrrr@{}}
\toprule
& \multicolumn{2}{c}{Goal} & \multicolumn{2}{c}{Goal + class} & \multicolumn{2}{c}{Part name}\\
\cmidrule(lr){2-3}\cmidrule(lr){4-5}\cmidrule(l){6-7}
Model & mIoU & Hit & mIoU & Hit & mIoU & Hit\\
\midrule
\multicolumn{7}{@{}l}{\textit{Annotation-based control}}\\[-1pt]
Whole object          & 31.9 & 25.2 & --- & --- & --- & --- \\
\midrule
\multicolumn{7}{@{}l}{\textit{Grounding and segmentation models}}\\[-1pt]
Florence-2-large$^{\dagger}$~\citep{xiao_florence-2_2024} & 11.8 & 7.7 & 13.5 & 9.0 & 15.0 & 13.9 \\
GroundingDINO~\citep{liu_grounding_2023} + SAM~2~\citep{ravi_sam_2024} & 6.0 & 2.5 & 3.4 & 0.5 & 8.2 & 5.0 \\
Sa2VA-8B~\citep{yuan_sa2va_2026} & 10.6 & 8.4 & 18.8 & 14.6 & 9.5 & 8.3 \\
LISA-7B~\citep{lai_lisa_2024} & 9.5 & 6.4 & 11.3 & 7.8 & 9.0 & 7.0 \\
SAM~3~\citep{carion_sam_2025} & 0.3 & 0.0 & 3.0 & 1.7 & 11.3 & 10.4 \\
AffordanceVLM-7B~\citep{wu_ragnet_2025} & 7.4 & 5.5 & 10.5 & 8.1 & 4.9 & 3.5 \\
\bottomrule
\end{tabular*}
\end{table}

\noindent
\textbf{Direct part localization is hard for specialized grounding models.}
From the goal alone, mask-predicting models reach at most 10.6\% mIoU and box-predicting models at most 11.8\%, both far below the 31.9\% mIoU obtained by simply returning the whole object mask.
Adding the object class or even the oracle part name does not help consistently: no model exceeds 18.8\% mIoU.
As \cref{fig:main_grounding_qualitative} illustrates, predicted regions also rarely shift when the goal changes on the same object.
SAM~3 returns an empty mask for 96.5\% of goal-only prompts, since a free-form goal does not name a concept it can segment, and recovers to 11.3\% mIoU once the part is named.
This underscores that existing grounding models struggle both to infer which part a goal requires and to segment that part even when it is named.

\subsection{Situated Track Results}
\label{sec:situated_results}

\Cref{tab:mllm_main} also reports the performance of the fifteen MLLMs on the situated track in the judgment and condition settings.
Since \emph{No} is the most frequent judgment in the benchmark (496 of 1,003 moments), we also report a baseline that always answers \emph{No}.

\noindent
\textbf{Strong part recognition does not ensure reliable situated reasoning.}
Closed-weight models reach 57.8--69.5\% per-moment accuracy in the judgment setting, and open-weight MLLMs at most 61.1\%, with seven of the twelve falling below the always-\emph{No} baseline (49.5\%).
On change pairs, where a model must be correct both before and after the scene changes, closed-weight models fall to 26.2--43.5\% despite reaching 72.6--94.5\% on static part selection, and open-weight models to at most 25.6\%.
Recognizing an object's parts and reading its current state are therefore separate abilities: closed-weight models have the first but not the second, and most open-weight models have neither, answering little better than a fixed guess.

\noindent
\textbf{Wrong visual evidence was chosen even with correct judgments.}
When models must also select the supporting visual condition, per-moment accuracy falls for 14 of the 15 models, and 17.0--30.8\% of open-weight predictions with a correct judgment select the wrong condition, often one that holds at another moment in the clip.
Even the strongest closed-weight model reaches only 45.2\% on change pairs in this setting.
Models can thus reach the right judgment without identifying what in the scene supports it. Because the wrong options are conditions that hold at other cutoffs of the same question, these errors reveal that current MLLMs, closed-weight ones included, cannot reliably tell which state holds at the queried moment.

\begin{figure}[t]
    \centering
    \includegraphics[width=\columnwidth]{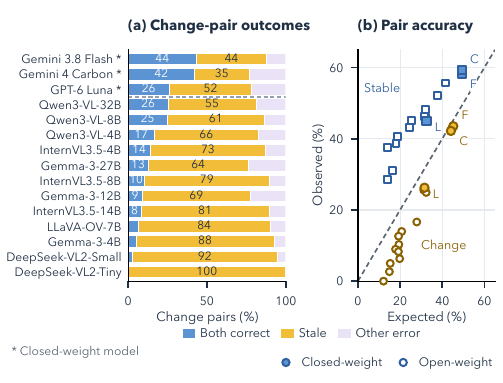}
    \caption{\textbf{Temporal inertia on the situated track} (judgment setting). (a) Predictions on change pairs split into both-correct, stale (same judgment at both cutoffs), and other errors. (b) Observed versus independent-error expected pair accuracy, showing lower change-pair and higher stable-pair scores across all models.}

    \vspace{-7mm}
    \label{fig:pair_diagnostics}
\end{figure}

\noindent
\textbf{Model judgments often stay the same when the scene changes.}
On change pairs, open-weight models give the same judgment at both cutoffs in 55.5--100.0\% of cases and closed-weight models in 35--52\%, the most common error for every model (\cref{fig:pair_diagnostics}a).
As a result, pair accuracy lies below the independent-error expectation on change pairs and above it on stable pairs for all fifteen models (\cref{fig:pair_diagnostics}b).
This shows that per-moment accuracy overstates situated reasoning: models' judgments are largely insensitive to the visual change that separates two cutoffs.

\noindent
\textbf{Qualitative examples.}
\Cref{fig:qualitative} shows the options that all fifteen MLLMs select at two cutoffs of an Applicability and an Observed Outcome question.
In the noodle-draining clip, twelve models correctly answer \emph{Yes} at 6.5\,s.
Once the noodles are in the strainer at 11.0\,s, however, five open-weight models still answer \emph{Yes}, and seven of the ten models answering \emph{No}, including two closed-weight models, select a condition that does not hold instead of recognizing that the transfer is complete.
The orange-package clip shows the opposite timing error.
At 2.5\,s, while the package is still in hand at the edge of the tray, eight open-weight models already answer \emph{Yes}.
After the package is released and moves out of view with the tray at 4.7\,s, eight open-weight models answer \emph{No}, most often stating that the package is held away from the tray, and four of them had answered \emph{Yes} at 2.5\,s.

\subsection{Ablation Study}
\label{sec:ablations}

\begin{figure}[t]
    \centering
    \includegraphics[width=\columnwidth]{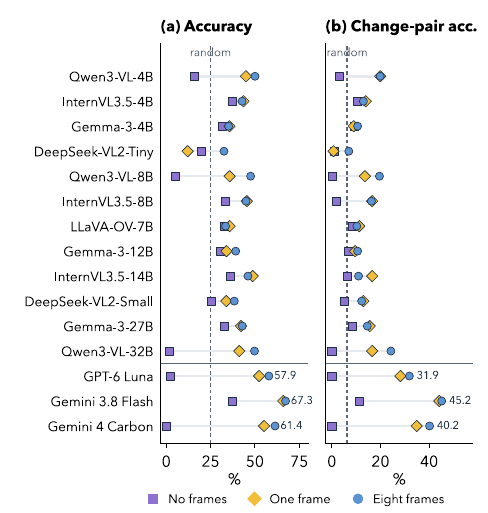}
    \caption{\textbf{Visual input ablations} in the condition setting: (a) per-moment accuracy and (b) change-pair accuracy with no frames, only the cutoff frame, and eight frames across all fifteen MLLMs.}
    \vspace{-4mm}
    \label{fig:input_controls}
\end{figure}

In the condition setting, we ablate visual inputs across all fifteen MLLMs (\cref{fig:input_controls}), and frame budgets, frame ordering and sampling, and option presentation on two 8B models, Qwen3-VL-8B and InternVL3.5-8B (\cref{tab:ablations}).

\noindent
\textbf{Earlier frames add little beyond the cutoff frame.}
Without any frames, models reach up to 37.3\% per-moment accuracy from option plausibility alone, above the 25.0\% chance level.
Comparing eight frames against only the cutoff frame yields clear change-pair gains mainly for stronger variants such as Qwen3-VL-8B and 32B.
This indicates that while online queries depend primarily on the cutoff frame and use earlier frames mainly to disambiguate transitions, most open-weight MLLMs perceive current visual states too weakly to benefit from additional history.

\begin{table}[t]
\centering
\caption{\textbf{Ablations on frame count, ordering, sampling, and option order (\%)} in the condition setting (per-moment Acc.\ and change-pair accuracy). For option rotation, we report the range of per-moment accuracy over the four option orders and, in parentheses, the share of moments with the same prediction under all four. $^{\dagger}$Exceeds context length.}
\label{tab:ablations}
\footnotesize
\setlength{\tabcolsep}{3.2pt}
\renewcommand{\arraystretch}{1.04}
\begin{tabular*}{\columnwidth}{@{\extracolsep{\fill}}lrrrr@{}}
\toprule
& \multicolumn{2}{c}{Qwen3-VL-8B} & \multicolumn{2}{c}{InternVL3.5-8B} \\
\cmidrule(lr){2-3} \cmidrule(l){4-5}
Setting & Acc. & Change & Acc. & Change \\
\midrule
Default (8 uniform frames) & 47.6 & 19.6 & 45.0 & 16.3 \\
\midrule
4 uniform frames           & 45.4 & 18.9 & 43.4 & 15.9 \\
16 uniform frames          & 49.0 & 20.6 & ---$^{\dagger}$ & ---$^{\dagger}$ \\
\cmidrule(l){1-5}
Reversed order (8 frames)  & 42.3 & 12.6 & 38.0 & 9.0  \\
Shuffled order (8 frames)  & 45.7 & 18.3 & 40.8 & 11.6 \\
\cmidrule(l){1-5}
Recent-biased (8 frames)   & 49.6 & 24.3 & 44.4 & 16.3 \\
Motion-based (8 frames)    & 47.2 & 20.3 & 44.3 & 15.3 \\
\cmidrule(l){1-5}
Option rotation & \multicolumn{2}{r}{47.0--48.9 (48.9\%)} & \multicolumn{2}{r@{}}{42.5--45.0 (43.8\%)} \\
\bottomrule
\end{tabular*}
\end{table}

\noindent
\textbf{Number of Frames, Sampling Strategy, and Frame Order.}
Increasing uniform sampling from 4 to 16 frames on Qwen3-VL-8B raises change-pair accuracy by only 1.7 points (from 18.9\% to 20.6\%).
Reversing the frame order lowers per-moment accuracy by 5.3--7.0 points and change-pair accuracy by 7.0--7.3 points, suggesting that models treat the last frame as the present state.
Consistent with this, recent-biased sampling raises change-pair accuracy on Qwen3-VL-8B from 19.6\% to 24.3\%, though not on InternVL3.5-8B, while motion-based sampling changes it by at most 1.0 point.
Rotating the four option letters leaves aggregate accuracy nearly unchanged, yet fewer than half of the moments receive the same prediction under all four orders (48.9\% and 43.8\%).
Supplying more or better-chosen frames therefore does not fix these errors: models rely on the last frame, and their individual answers change with something as superficial as option order.
\section{Conclusion}
\label{sec:conclusion}

We introduce a benchmark for situated affordance understanding that evaluates whether models can identify the object part serving a goal and judge whether an intended action is applicable or achieved as the scene changes.
Posing the same question at multiple cutoffs and requiring the supporting visual condition tests whether judgments follow the current visual evidence.
Our experiments show that closed-weight MLLMs reliably select functional parts, yet all models struggle across scene changes and often justify correct judgments with the wrong condition.
We stress the need for further research on situated reasoning in MLLMs, suggesting that future work could focus on architectures and training methods that track object states over time and ground each judgment in the evidence visible at that moment.
We believe our benchmark provides a valuable testbed for advancing egocentric assistants that reason about how objects can be used as scenes evolve.
\newpage
\section*{LLM Usage Statement}
In benchmark construction (\cref{sec:benchmark}), Claude Sonnet 5.5 was used to propose initial part-merge groupings, candidate goal banks, and draft interaction questions; all model-generated proposals were manually reviewed, refined, and verified by human annotators, and multimodal large language models are evaluated strictly as benchmark subjects in \cref{sec:experiments}. During manuscript preparation, large language models (including Claude and Gemini) were used to assist with language editing, phrasing refinement, and \LaTeX{} formatting. All experimental designs, data annotations, numerical results, and scientific claims were verified by the authors, who take full responsibility for the entire content of this paper.

{
    \small
    \bibliographystyle{ieeenat_fullname}
    \bibliography{main}
}

\clearpage
\maketitlesupplementary
\appendix
\renewcommand{\thefigure}{\Alph{section}\arabic{figure}}
\renewcommand{\thetable}{\Alph{section}\arabic{table}}
\makeatletter\@addtoreset{figure}{section}\@addtoreset{table}{section}\makeatother

\makeatletter
\providecommand{\suppcontentslink}[2]{\@ifundefined{hyperref}{#2}{\hyperref[#1]{#2}}}
\providecommand{\suppcontentsnum}[1]{\@ifundefined{hyperref}{\ref{#1}}{\ref*{#1}}}
\makeatother
\newcommand{\suppcontentssec}[2]{%
  \par\noindent\textbf{\suppcontentslink{#1}{\suppcontentsnum{#1}\enspace #2}}%
  \nobreak\dotfill\nobreak\pageref{#1}\par}
\newcommand{\suppcontentssub}[2]{%
  \par\noindent\hspace*{0.8em}\suppcontentslink{#1}{\suppcontentsnum{#1}\enspace #2}%
  \nobreak\dotfill\nobreak\pageref{#1}\par}

\noindent{\large\bfseries Contents}\par\smallskip
{\footnotesize
\setlength{\parskip}{0.5pt}
\suppcontentssec{sec:dataset_statistics}{Dataset Statistics}
\suppcontentssub{sec:source}{Static Track}
\suppcontentssub{sec:splits}{Situated Track}
\suppcontentssec{sec:quality_control}{Quality Control and Human Study}
\suppcontentssub{sec:static_question_review}{Static Track Verification}
\suppcontentssub{sec:screening}{Situated Track Verification and Agreement}
\suppcontentssub{sec:human}{Human Performance}
\suppcontentssec{sec:moved_tables}{Additional Results}
\suppcontentssub{sec:error_static}{Functional-Part Selection by Part Size}
\suppcontentssub{sec:error_type}{Situated Results by Question Type}
\suppcontentssec{sec:qualitative}{Qualitative Examples}
\suppcontentssub{sec:qual_static}{Static Track}
\suppcontentssub{sec:qual_samples}{Situated Track}
\suppcontentssec{sec:data}{Construction Details and Prompts}
\suppcontentssub{sec:static_parts}{Static Track Construction}
\suppcontentssub{sec:situated_question_drafting}{Situated Track Construction}
\suppcontentssub{sec:construction_prompts}{Construction Prompts}
\suppcontentssub{sec:eval_prompts}{Evaluation Prompts}
\suppcontentssec{sec:comparison_criteria}{Benchmark Comparison Notes}
\suppcontentssec{sec:limitations}{Limitations and Future Work}
\suppcontentssec{sec:release}{Release, License, and Ethics}
}
\medskip

\section{Dataset Statistics}
\label{sec:dataset_statistics}

\subsection{Static Track}
\label{sec:source}

\begin{figure}[t]
    \centering
    \includegraphics[width=\columnwidth]{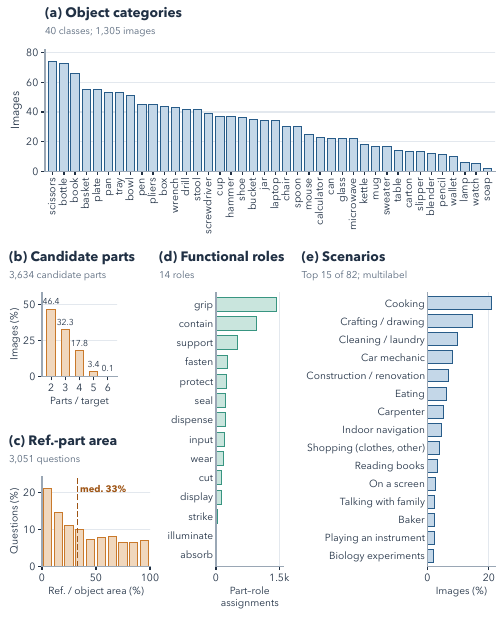}
    \caption{\textbf{Static track statistics.} (a) Images per object category. (b) Candidate parts per target object. (c) Functional-part area relative to the candidate-part area of the target object across 3,051 questions (median: 33\%). (d) Functional roles of parts; a part may serve multiple roles. (e) Top 15 of the 82 Ego4D scenarios, ranked by their share of images.}
    \label{fig:static_stats}
\end{figure}

\Cref{fig:static_stats} gives the full distributions behind the static-track statistics in Sec.~\ref{sec:static_curation} of the main paper. The functional part covers a median of 33\% of the candidate-part area of the target object, and in 35.7\% of questions it covers less than 20\%. \Cref{sec:error_static} relates this area ratio to accuracy.

\subsection{Situated Track}
\label{sec:splits}

\begin{figure}[t]
    \centering
    \includegraphics[width=\columnwidth]{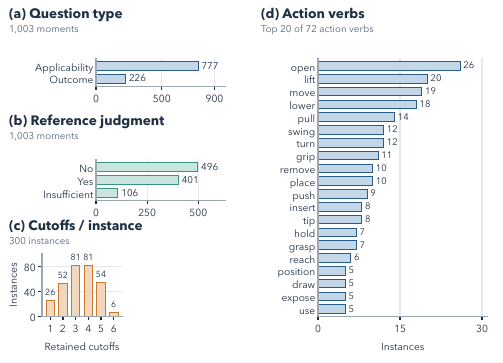}
    \caption{\textbf{Situated track statistics.} (a) Moments by question type. (b) Moments by reference judgment. (c) Cutoffs per interaction instance. (d) Top 20 of the 72 action verbs, counted over all 300 interaction instances.}
    \label{fig:situated_stats}
\end{figure}

\Cref{fig:situated_stats} gives the full distributions behind the situated-track statistics in Sec. 3.3 of the main paper. Of the 1,003 moments, 777 are Applicability moments and 226 are Observed Outcome moments, and \cref{tab:judgment_by_type} gives their reference judgments. Most interaction instances have three or four retained cutoffs (81 instances each). The 300 instances span 72 action verbs, most commonly \emph{open}, \emph{lift}, \emph{move}, and \emph{lower}.

\begin{table}[!b]
\centering
\caption{\textbf{Reference judgments by question type} across all 1,003 moments of the situated track.}
\label{tab:judgment_by_type}
\small\setlength{\tabcolsep}{4pt}
\begin{tabular*}{\columnwidth}{@{\extracolsep{\fill}}lrrrr@{}}
\toprule
Question type & Yes & No & Insuff. & Total\\
\midrule
Applicability    & 315 & 373 & 89 & 777\\
Observed Outcome & 86 & 123 & 17 & 226\\
\midrule
Total            & 401 & 496 & 106 & 1,003\\
\bottomrule
\end{tabular*}
\end{table}

\section{Quality Control and Human Study}
\label{sec:quality_control}

\subsection{Static Track Verification}
\label{sec:static_question_review}

Three undergraduate computer science annotators refine the proposed mask merges against the images and PACO masks and cross-review them, referring disputed cases to the first author. Retaining only images where all target instances pass inspection yields 1,718 of the 2,000 images. After goal matching, we keep only objects matched to at least two goals with pairwise-disjoint functional parts, and a final human review of each question against the image and its candidate regions leaves 1,305 images and 3,051 questions.

\subsection{Situated Track Verification and Agreement}
\label{sec:screening}

Because the reference labels are written after viewing the full clip, a second annotator who has not seen the clip verifies each moment using only the video up to its cutoff. We keep the 1,003 of 1,550 candidate moments (64.7\%) for which exactly one option fits.

To measure agreement, we draw a stratified subset of 42 interaction instances with 145 moments. Two annotators independently record a judgment and select a supporting condition for each moment from the video up to its cutoff, without access to the reference labels or the full clip. They agree with each other on 141 of 145 judgments (97.2\%; Cohen's $\kappa=0.950$) and 139 of 145 supporting conditions (95.9\%; $\kappa=0.945$). \Cref{tab:iaa_agreement} reports agreement by question type.

\begin{table}[t]
\centering
\caption{\textbf{Agreement between two independent annotators.} Condition agreement uses condition identities rather than shuffled option letters.}
\label{tab:iaa_agreement}
\small\setlength{\tabcolsep}{2pt}
\begin{tabular*}{\columnwidth}{@{\extracolsep{\fill}}lrrr@{}}
\toprule
Subset & Moments & Judgment & Condition\\
\midrule
All & 145 & 141/145 (97.2\%) & 139/145 (95.9\%)\\
Applicability & 108 & 106/108 (98.1\%) & 104/108 (96.3\%)\\
Observed Outcome & 37 & 35/37 (94.6\%) & 35/37 (94.6\%)\\
\bottomrule
\end{tabular*}
\end{table}

\subsection{Human Performance}
\label{sec:human}
\label{sec:human_model_comparison}

\begin{figure*}[!tp]
  \centering
  \includegraphics[width=\textwidth,keepaspectratio]{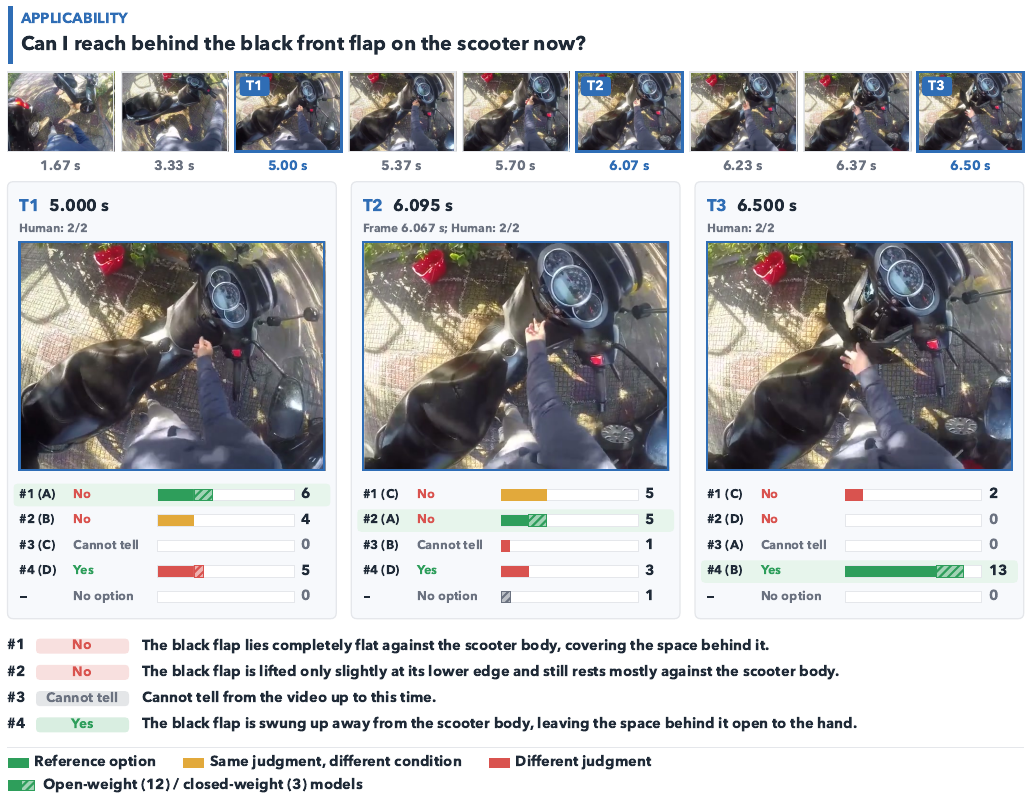}
  \caption{\textbf{Applicability: Accessing the compartment behind a scooter flap.}
  The reference judgment stays \emph{No} while the flap is closed and becomes \emph{Yes} once the flap opens enough to expose the compartment.
  At the second cutoff, five models select the outdated fully-closed condition with the correct \emph{No} judgment, and only five select the reference condition.}
  \label{fig:supp_situated_iaa_31}
\end{figure*}

\begin{figure*}[!tp]
  \centering
  \includegraphics[width=\textwidth,keepaspectratio]{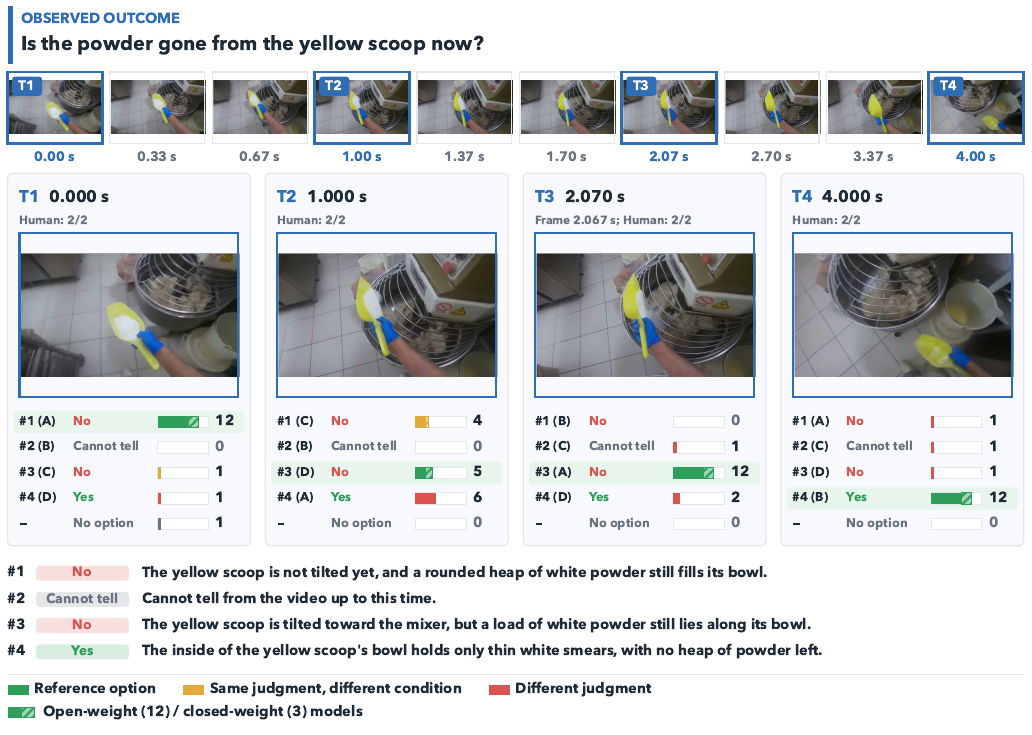}
  \caption{\textbf{Observed Outcome: Emptying a powder scoop.}
  The reference stays \emph{No} while powder remains in the scoop, even as the scoop moves, and becomes \emph{Yes} once the powder has been emptied. The supporting condition changes before the judgment does. At the second cutoff, six models already answer \emph{Yes}.}
  \label{fig:supp_situated_iaa_22}
\end{figure*}

\noindent\textbf{Situated track.}
We compare the same two annotators with the fifteen MLLMs on this subset of 42 interaction instances, 145 moments, and 90 eligible pairs (38 change and 52 stable). Human accuracy is computed against the reference labels over all 290 answers, scoring the recorded judgment and condition separately (\cref{tab:human_model_subset}). Humans reach 97.2\% judgment and 95.2\% condition accuracy per moment, and 92.1\% and 81.6\% on change pairs. Closed-weight models reach 54.5--73.1\% and 67.6--79.3\% per moment, but only 23.7--47.4\% and 47.4--63.2\% on change pairs, while open-weight models reach at most 36.8\% and 31.6\% on change pairs. The human--model gap is particularly pronounced for judgment accuracy on change pairs, while condition accuracy on these pairs also remains below human performance. The scooter-flap and powder-scoop examples (\cref{fig:supp_situated_iaa_31,fig:supp_situated_iaa_22}) illustrate two common errors: models either select the correct judgment with a supporting condition that does not hold or answer \emph{Yes} before the intended outcome is achieved.

\smallskip
\noindent\textbf{Static track.}
We sample 60 Functional-Part Selection questions by stratified random sampling over object category and single- versus multi-part format, covering all 40 categories. Three annotators who were not involved in constructing or reviewing these questions answer all 60 with the image and the numbered candidate regions. The three annotators answer 60, 59, and 60 questions correctly, respectively (99.4\% overall). For context, closed-weight models achieve 72.6--94.5\% accuracy and open-weight models achieve 36.4--46.2\% on the full track (Tab.~\ref{tab:mllm_main} of the main paper).

\begin{table*}[t]
\centering
\caption{\textbf{Human and model performance on the agreement subset (\%).} 145 moments and 90 pairs (38 change, 52 stable); human results pool both annotators. Columns follow Tab.~\ref{tab:mllm_main} of the main paper.}
\label{tab:human_model_subset}
\small\setlength{\tabcolsep}{4.3pt}
\begin{tabular*}{\textwidth}{@{\extracolsep{\fill}}llrrrrrrr@{}}
\toprule
& & \multicolumn{4}{c}{Judgment Setting} & \multicolumn{3}{c}{Condition Setting}\\
\cmidrule(lr){3-6}\cmidrule(l){7-9}
& & & & \multicolumn{2}{c}{Pair acc.} & & \multicolumn{2}{c}{Pair acc.}\\
\cmidrule(lr){5-6}\cmidrule(l){8-9}
Group & Model & Acc. & Bal. acc. & Change & Stable & Acc. & Change & Stable\\
\midrule
Ref. & Human & \textbf{97.2} & \textbf{98.1} & \textbf{92.1} & \textbf{95.2} & \textbf{95.2} & \textbf{81.6} & \textbf{93.3}\\
\midrule
Closed & GPT-6 Luna       & 54.5 & 56.7 & 23.7 & 42.3 & 67.6 & 47.4 & 53.8\\
& Gemini 3.8 Flash & 73.1 & 64.7 & 47.4 & 67.3 & 79.3 & 63.2 & 71.2\\
& Gemini 4 Carbon  & 62.8 & 58.0 & 39.5 & 48.1 & 77.2 & 57.9 & 61.5\\
\midrule
Open & Qwen3-VL-4B        & 58.6 & 62.1 & 36.8 & 50.0 & 54.5 & 31.6 & 34.6\\
& InternVL3.5-4B     & 52.4 & 39.6 & 15.8 & 42.3 & 49.7 & 5.3 & 40.4\\
& Gemma-3-4B-IT      & 43.4 & 41.0 & 5.3 & 40.4 & 33.8 & 13.2 & 13.5\\
& DeepSeek-VL2-Tiny  & 39.3 & 33.3 & 0.0 & 38.5 & 42.1 & 15.8 & 25.0\\
& Qwen3-VL-8B        & 62.8 & 58.4 & 31.6 & 55.8 & 47.6 & 23.7 & 34.6\\
& InternVL3.5-8B     & 51.7 & 39.5 & 7.9 & 46.2 & 52.4 & 26.3 & 42.3\\
& LLaVA-OneVision-7B & 51.7 & 49.3 & 10.5 & 46.2 & 25.5 & 7.9 & 9.6\\
& Gemma-3-12B-IT     & 43.4 & 56.1 & 7.9 & 30.8 & 37.9 & 21.1 & 19.2\\
& InternVL3.5-14B    & 50.3 & 39.6 & 21.1 & 44.2 & 51.0 & 13.2 & 36.5\\
& DeepSeek-VL2-Small & 44.1 & 39.1 & 2.6 & 46.2 & 42.1 & 23.7 & 19.2\\
& Gemma-3-27B-IT     & 42.8 & 55.8 & 7.9 & 32.7 & 49.0 & 15.8 & 32.7\\
& Qwen3-VL-32B       & 60.7 & 64.3 & 21.1 & 51.9 & 47.6 & 23.7 & 32.7\\
\bottomrule
\end{tabular*}
\end{table*}

\section{Additional Results}
\label{sec:moved_tables}

\subsection{Functional-Part Selection by Part Size}
\label{sec:error_static}

We group Functional-Part Selection questions by the area of the functional part, measured as the union of its masks divided by the union of all candidate-part masks of the target object. Accuracy is lowest on the smallest parts for all three models in \cref{tab:static_role_area}(a), and rises steadily with part size for Gemini 3.8 Flash and Qwen3-VL-32B. Two other factors vary with part size. Questions in the smallest bin have more candidates than those in the largest bin (3.22 vs.\ 2.59 on average), which partly explains why random-choice accuracy also rises with part size. Accuracy also falls as the whole object becomes smaller in the image (\cref{tab:static_role_area}(b)): the target object covers a median of 2.31\% of the image, and 26.7\% of target objects cover less than 1\% of it.

To control for these factors, we reweight the smallest and largest part-size bins to the same distribution of candidate count, single- versus multi-part format, and object-to-image area, using only strata present in both bins and weighting each by its pooled frequency. After this adjustment, accuracy remains higher for the largest than the smallest parts by 8.8, 5.3, and 5.2 percentage points for Gemini 3.8 Flash, Gemini 4 Carbon, and Qwen3-VL-32B, respectively. This advantage persists under an alternative object-size binning and after removing sparse strata. Small functional parts are therefore harder to select even for the strongest models, beyond the effect of smaller objects or of more candidate regions.

\begin{table}[t]
\centering
\caption{\textbf{Functional-Part Selection accuracy (\%) by (a) functional-part area relative to the target object and (b) target-object area relative to the image.} \emph{Rand.}: random-choice accuracy; dashes indicate unreported values.}
\label{tab:static_role_area}
\footnotesize\setlength{\tabcolsep}{3pt}
\begin{tabular*}{\columnwidth}{@{\extracolsep{\fill}}lrrrrr@{}}
\toprule
Area ratio & $N$ & Rand. & Flash & Carbon & Qwen32B \\
\midrule
\multicolumn{6}{@{}l}{\emph{(a) Functional part / target object}}\\
$<10\%$      & 642   & 34.1 & 83.0 & 91.7 & 39.1 \\
$10$--$25\%$ & 613   & 34.9 & 86.5 & 93.6 & 43.4 \\
$25$--$50\%$ & 701   & 36.7 & 90.7 & 96.1 & 48.1 \\
$\ge50\%$    & 1,095 & 40.8 & 92.5 & 95.4 & 50.9 \\
\midrule
\multicolumn{6}{@{}l}{\emph{(b) Target object / image}}\\
$<1\%$       & 797   & --- & 81.6 & 90.0 & 42.2 \\
$1$--$5\%$   & 1,426 & --- & 89.6 & 95.1 & 43.8 \\
$5$--$20\%$  & 707   & --- & 94.3 & 97.3 & 51.8 \\
$\ge20\%$    & 121   & --- & 96.7 & 100.0 & 69.4 \\
\bottomrule
\end{tabular*}
\end{table}

\subsection{Situated Results by Question Type}
\label{sec:error_type}

\Cref{tab:by_question_type} splits the situated results into the 777 Applicability and 226 Observed Outcome moments. In the judgment setting, 12 of the 15 models are more accurate on Observed Outcome, and 13 of 15 show the same trend under balanced accuracy, suggesting that the difference is not solely explained by the different judgment frequencies of the two types. In the condition setting, however, only six models are more accurate on Observed Outcome and one is tied. The advantage on Observed Outcome in the judgment setting therefore does not consistently extend to identifying the visible conditions that support these judgments.

\begin{table*}[t]
\centering
\caption{\textbf{Situated results by question type (\%).} Acc.\ and Bal.\ acc.: per-moment and balanced accuracy in the judgment setting. Cond.\ acc.: per-moment accuracy in the condition setting.}
\label{tab:by_question_type}
\small\setlength{\tabcolsep}{4pt}
\begin{tabular*}{\textwidth}{@{\extracolsep{\fill}}llrrrrrr@{}}
\toprule
& & \multicolumn{3}{c}{Applicability ($N=777$)} & \multicolumn{3}{c}{Observed Outcome ($N=226$)} \\
\cmidrule(lr){3-5}\cmidrule(l){6-8}
Group & Model & Acc. & Bal. acc. & Cond.\ acc. & Acc. & Bal. acc. & Cond.\ acc. \\
\midrule
Closed & GPT-6 Luna          & 54.4 & 52.8 & 58.2 & 69.5 & 60.5 & 57.1 \\
& Gemini 3.8 Flash    & 68.5 & 60.9 & 68.0 & 73.0 & 62.7 & 65.0 \\
& Gemini 4 Carbon     & 66.9 & 63.4 & 61.5 & 73.9 & 66.2 & 61.1 \\
\midrule
Open & Qwen3-VL-4B         & 52.5 & 53.9 & 51.2 & 62.8 & 57.4 & 46.5 \\
& InternVL3.5-4B      & 50.8 & 39.8 & 41.4 & 58.0 & 43.3 & 47.3 \\
& Gemma-3-4B-IT       & 43.1 & 35.7 & 35.6 & 42.0 & 35.1 & 33.6 \\
& DeepSeek-VL2-Tiny   & 40.8 & 33.5 & 33.5 & 38.1 & 33.3 & 29.6 \\
& Qwen3-VL-8B         & 59.1 & 53.2 & 47.2 & 68.1 & 58.2 & 48.7 \\
& InternVL3.5-8B      & 51.0 & 40.1 & 45.8 & 57.5 & 45.2 & 42.0 \\
& LLaVA-OneVision-7B  & 47.4 & 40.0 & 34.4 & 54.0 & 46.1 & 30.5 \\
& Gemma-3-12B-IT      & 40.5 & 46.4 & 38.2 & 46.9 & 47.1 & 42.5 \\
& InternVL3.5-14B     & 46.2 & 37.8 & 44.9 & 59.7 & 47.3 & 50.0 \\
& DeepSeek-VL2-Small  & 44.3 & 37.7 & 38.1 & 44.2 & 40.4 & 39.4 \\
& Gemma-3-27B-IT      & 40.9 & 44.9 & 42.9 & 53.1 & 55.5 & 42.9 \\
& Qwen3-VL-32B        & 56.1 & 55.9 & 48.9 & 73.9 & 65.9 & 52.7 \\
\bottomrule
\end{tabular*}
\end{table*}

\section{Qualitative Examples}
\label{sec:qualitative}

\subsection{Static Track}
\label{sec:qual_static}

\begin{figure*}[t]
  \centering
  \includegraphics[width=\textwidth]{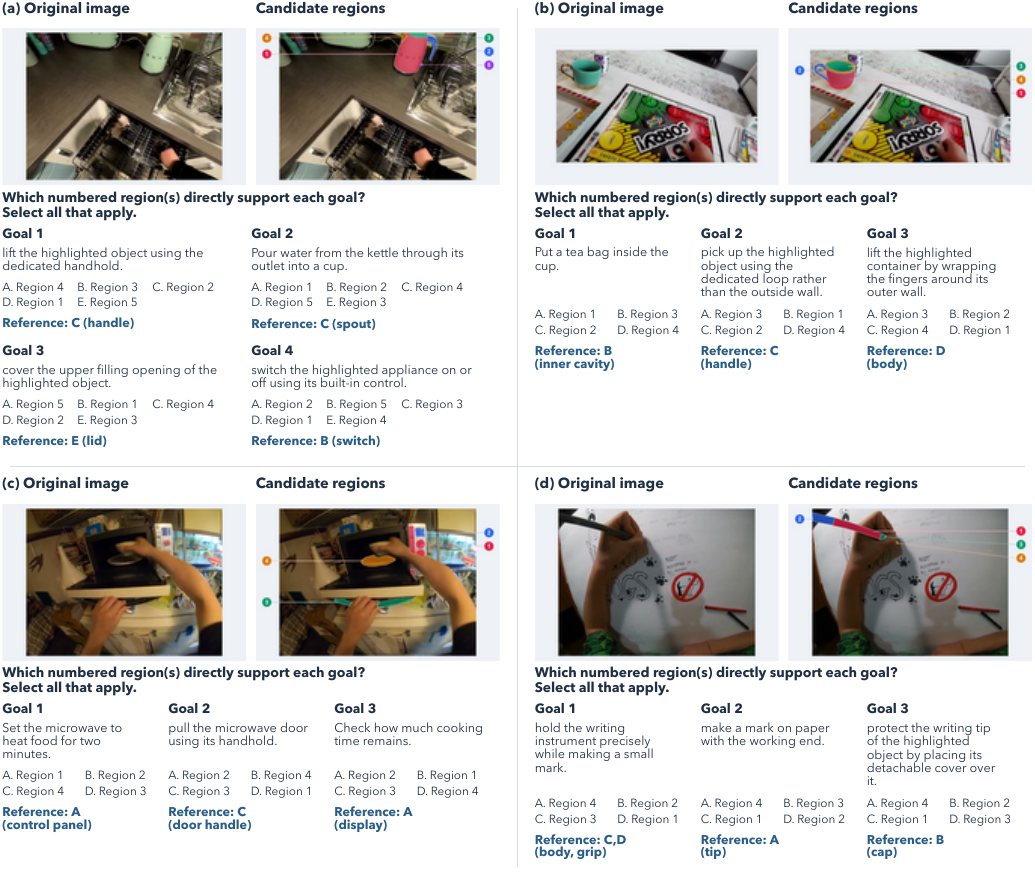}
  \caption{\textbf{Additional Functional-Part Selection examples.}
  Thirteen goals across four objects: (a) kettle, (b) cup, (c) microwave, and (d) pen.
  Different goals on the same object require different functional parts.
  In (d), Goal 1 has two functional parts (\emph{body} and \emph{grip}), both of which must be selected under exact-set accuracy.
  Reference answers and part names are not shown to the models.}
  \label{fig:static_multigoal_grid}
\end{figure*}

\Cref{fig:static_multigoal_grid} shows additional Functional-Part Selection examples, where different goals on the same object require different functional parts.

\subsection{Situated Track}
\label{sec:qual_samples}
\label{sec:qual_predictions}

We show six additional examples from the agreement subset, four Applicability and two Observed Outcome questions, each asked at three to five cutoffs. The top row shows the video timeline, with outlined frames marking the last frame of the sampled model input at each cutoff; the other timeline frames provide visual context. Each cutoff panel enlarges this frame, the last of up to eight frames sampled from the video prefix (\cref{sec:eval_prompts}), and shows how many of the fifteen MLLMs select each option in the condition setting. Condition IDs (\#1--\#4) are fixed within each example and refer to the condition texts at the bottom. As in Fig.~\ref{fig:qualitative} of the main paper, green marks the reference option, yellow an option with the reference judgment but a different condition, and red an option with a different judgment. Solid bars denote open-weight models, and hatched bars denote closed-weight models.

\begin{figure*}[!tp]
  \centering
  \includegraphics[width=\textwidth,keepaspectratio]{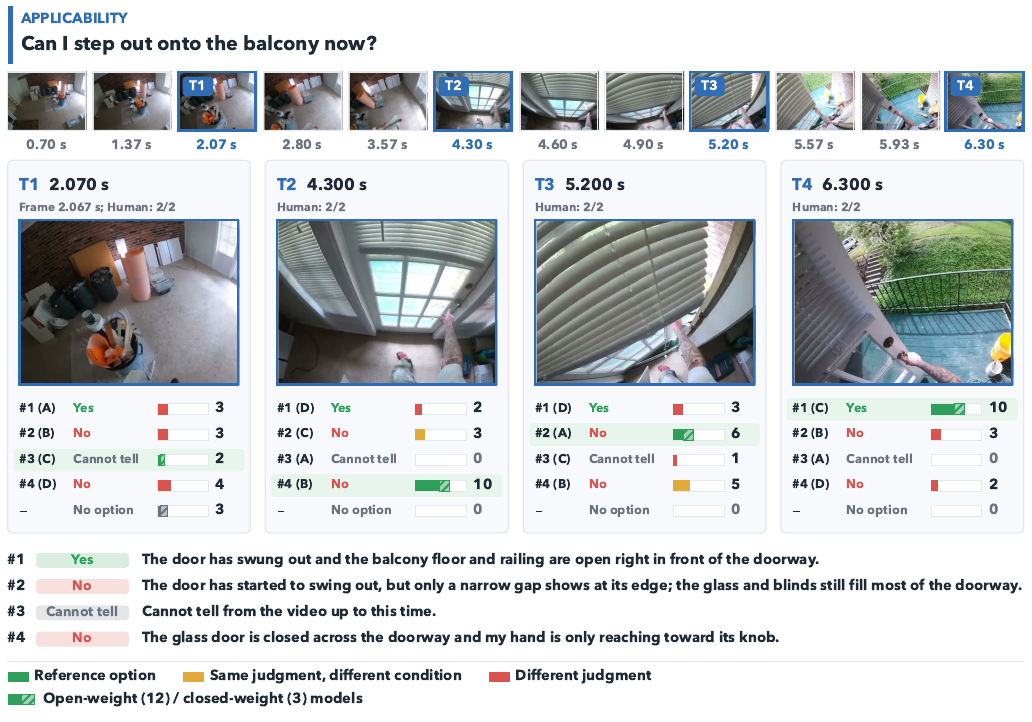}
  \caption{\textbf{Applicability: Access to a balcony.}
  The reference judgment changes from \emph{Insufficient Evidence} to \emph{No} and finally \emph{Yes} as the doorway comes into view and becomes accessible. Two different conditions support the successive \emph{No} judgments.}
  \label{fig:supp_situated_iaa_26}
\end{figure*}

\begin{figure*}[!tp]
  \centering
  \includegraphics[width=\textwidth,keepaspectratio]{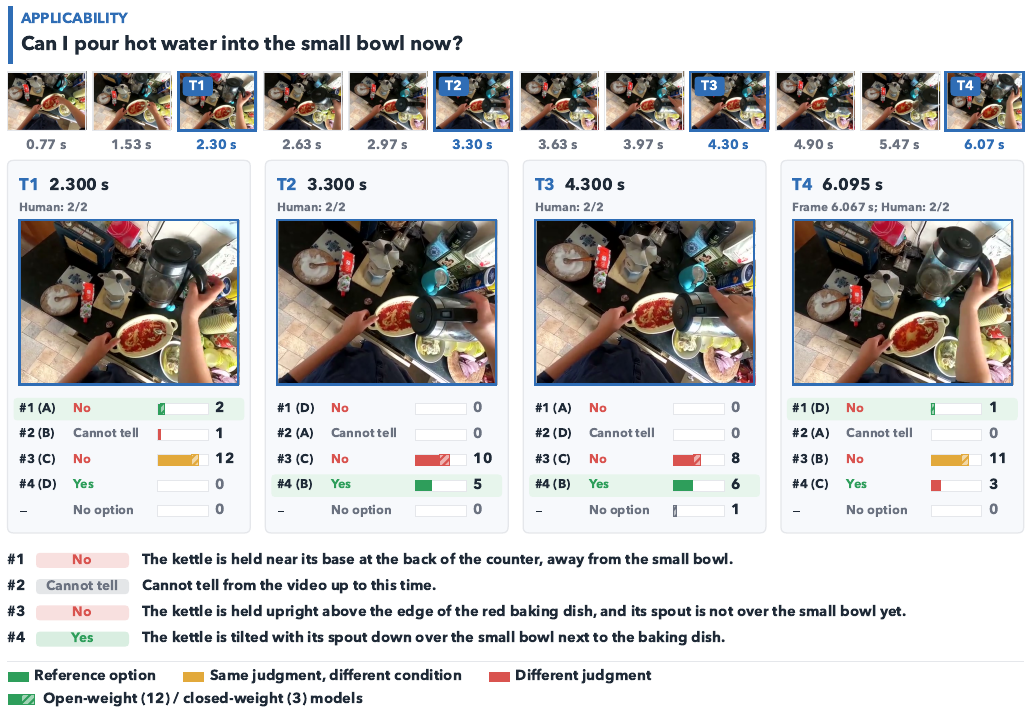}
  \caption{\textbf{Applicability: Pouring from a kettle.}
  The reference sequence is \emph{No} $\rightarrow$ \emph{Yes} $\rightarrow$ \emph{Yes} $\rightarrow$ \emph{No}: the action becomes applicable and later stops being applicable. Many models select a \emph{No} option even at the two \emph{Yes} cutoffs.}
  \label{fig:supp_situated_iaa_28}
\end{figure*}

\begin{figure*}[!tp]
  \centering
  \includegraphics[width=\textwidth,keepaspectratio]{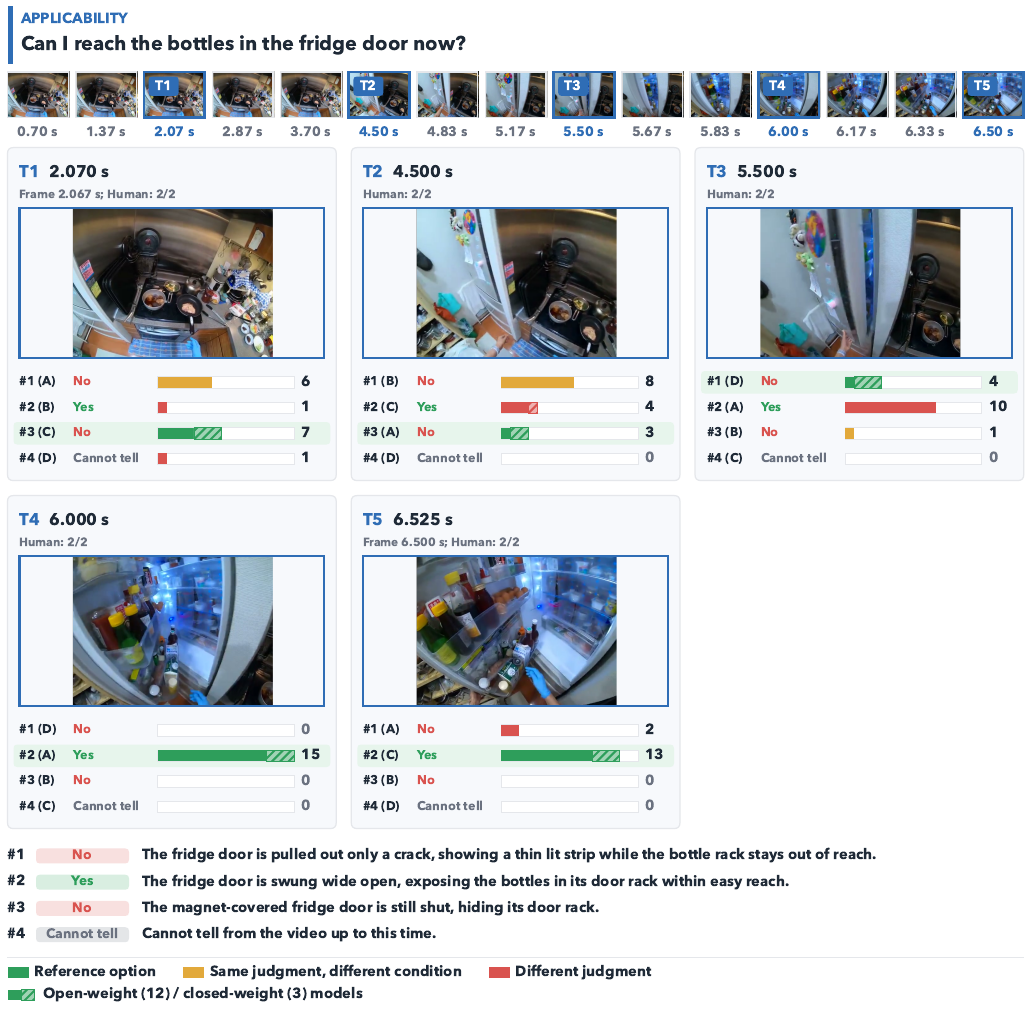}
  \caption{\textbf{Applicability: Reaching bottles in a refrigerator door.}
  The reference stays \emph{No} as the door goes from closed to partially open, and becomes \emph{Yes} once the bottles are accessible. At the third cutoff, ten of the fifteen models already answer \emph{Yes}.}
  \label{fig:supp_situated_iaa_29}
\end{figure*}

\begin{figure*}[!tp]
  \centering
  \includegraphics[width=\textwidth,keepaspectratio]{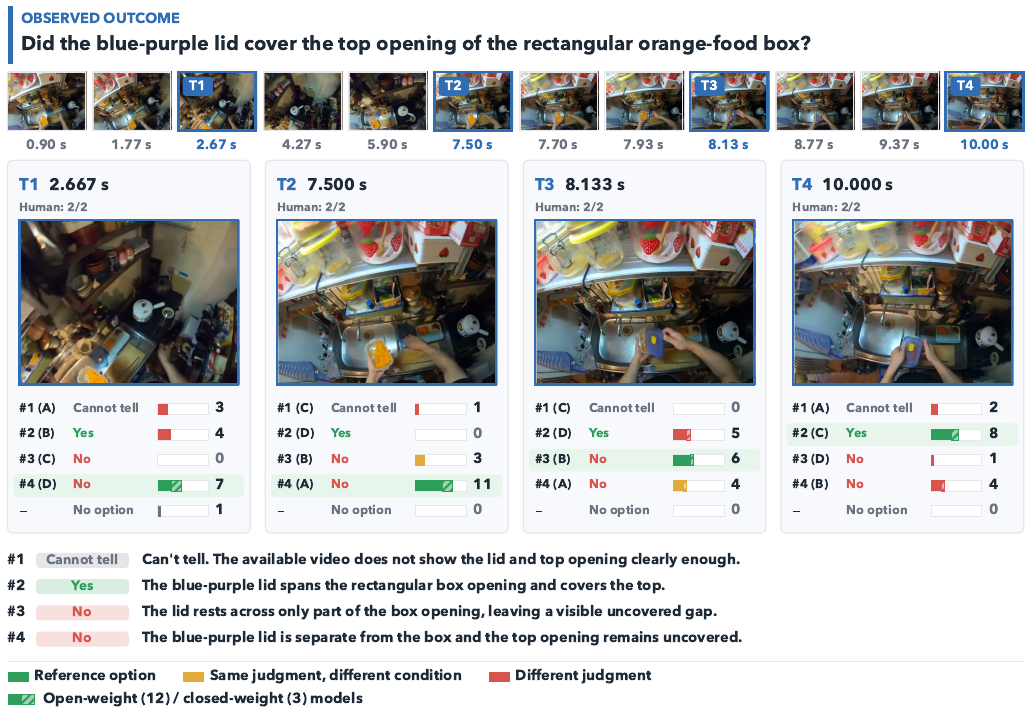}
  \caption{\textbf{Observed Outcome: Covering a box with a lid.}
  The reference sequence is \emph{No} $\rightarrow$ \emph{No} $\rightarrow$ \emph{No} $\rightarrow$ \emph{Yes}.
  The supporting condition changes from the lid being separate from the box to the lid partially covering its opening, before the lid fully covers the box.}
  \label{fig:supp_situated_iaa_41}
\end{figure*}

\section{Construction Details and Prompts}
\label{sec:data}
\label{sec:construction_details}

This section gives further details of the construction in Secs.~3.2 and 3.3 of the main paper.

\subsection{Static Track Construction}
\label{sec:static_parts}
\label{sec:static_goals}

\noindent\textbf{Semantic parts.}
PACO annotates fine-grained part masks~\citep{ramanathan_paco_2023}, several of which a person would name and use as one part. Claude Sonnet 5.5 screens PACO parts and proposes semantic merges from the part names of each object category (prompts in \cref{sec:construction_prompts}), and annotators refine and cross-review these proposals. The mask of a merged part is the pixel-wise union of its members. For example, \emph{bottle:cap} merges \{cap, closure, top\}, and \emph{bottle:body} merges \{body, shoulder, heel, base, label\}. The screening prompt uses nine coarse affordance types (e.g., \emph{grasp}) to guide which parts are kept as standalone targets. After merging, annotators assign each part one or more of 14 functional roles, which describe what the part provides (e.g., \emph{grip}): contain, seal, dispense, cut, support, grip, display, input, illuminate, protect, fasten, absorb, wear, and strike.

\noindent\textbf{Goals.}
Claude Sonnet 5.5 writes a bank of everyday goals, each paired with the type of part it requires, and annotators review both the goals and their part types. The goals are matched to the parts of one target object per image, so that all candidates lie on the same object. Some goals require several parts, such as both the \emph{body} and \emph{grip} for holding a pen precisely; these 40 multi-part questions are scored by exact-set accuracy, so every required part must be selected.

\subsection{Situated Track Construction}
\label{sec:situated_question_drafting}
\label{sec:situated_details}
\label{sec:relation_construction}
\label{sec:vqa_conversion}
\label{sec:condition_details}

\noindent\textbf{Questions.}
After a shared calibration on two clips, four undergraduate annotators write the 300 interaction questions. Claude Sonnet 5.5 proposes candidate questions where applicable, and annotators refine these drafts or write questions from scratch, with over two-thirds manually written or rewritten. Watching the full clip can change the question type itself, as in the noodle-draining example in \cref{sec:construction_prompts}.

\noindent\textbf{Cutoffs and labels.}
For each question, annotators initially choose at least two cutoffs, placing one before and one after any relevant state change; the judgment need not differ between cutoffs. At each cutoff, they record the reference judgment and its supporting condition given only what has been shown so far. Only cutoffs that pass the cross-verification in \cref{sec:screening} are retained, so some instances have fewer retained cutoffs than originally annotated. Pairs are formed only from adjacent annotated cutoffs that are both retained. Applicability conditions describe the visible states that allow or block the action, not whether the action has already started. Insufficient Evidence is used when the decisive cues are out of view, and hidden properties are never inferred from the object category alone.

\noindent\textbf{Options.}
The judgment setting presents the three judgments in a fixed order. In the condition setting, the correct option uses the condition annotated at the current cutoff, while the wrong options take theirs from other cutoffs of the same question, including one that repeats the correct judgment with a different condition when available. Option sets may also include additional alternative conditions, such as an Insufficient Evidence option. Option letters are shuffled at each cutoff. \Cref{tab:option_example} shows one question: the two \emph{No} judgments correspond to different visible conditions, the bottle not yet over the cup and the cap still on.

\begin{table}[t]
\centering
\caption{\textbf{Options of one question across its four cutoffs} and the letter assigned to each option at each cutoff. Bold letters mark the correct option.}
\label{tab:option_example}
\small\setlength{\tabcolsep}{3pt}
\begin{tabularx}{\columnwidth}{@{}Ycccc@{}}
\toprule
\multicolumn{5}{@{}p{\columnwidth}@{}}{\emph{If I tilt this bottle toward the small cup now, without any other adjustment, would liquid be able to enter the cup?}}\\
\midrule
Option & 1.40\,s & 2.80\,s & 3.22\,s & 10.50\,s\\
\midrule
No. The cup and the bottle are not near each other to pour. & \textbf{D} & C & D & D\\
Yes. The bottle is above the cup and liquid can be poured. & B & \textbf{B} & \textbf{B} & A\\
No. The cap is on the bottle. & C & A & A & \textbf{B}\\
Cannot tell from the video up to this time. & A & D & C & C\\
\bottomrule
\end{tabularx}
\end{table}

\subsection{Construction Prompts}
\label{sec:construction_prompts}

Claude Sonnet 5.5 contributes initial proposals for part screening, semantic-part merging, goal-bank writing, and question drafting, which human annotators review and refine. \Cref{fig:prompt_parts,fig:prompt_bottle,fig:prompt_merging,fig:prompt_goals,fig:prompt_drafting} give the instructions and representative outputs for these steps.

\noindent\textbf{Part screening and merging (static track).}
The screening prompt (\cref{fig:prompt_parts}) assesses PACO \texttt{object:part} pairs, as illustrated by the \emph{bottle} excerpt in \cref{fig:prompt_bottle}. Parts dropped as standalone targets may still contribute to merged parts: \emph{label} and \emph{shoulder}, for example, are included in \emph{bottle:body} after human review (\cref{sec:static_parts}). The separate merging prompt (\cref{fig:prompt_merging}) groups provided PACO part names by physical region and flags ambiguous names for human review.

\begin{promptfigure}
\begin{lstlisting}[style=prompt,frame=single,breaklines=true,breakatwhitespace=false,columns=fullflexible,keepspaces=true,breakindent=0pt,aboveskip=3pt,belowskip=1pt]
You are an expert in egocentric vision and daily activity understanding.
Your task is to evaluate PACO `object:part` pairs for an egocentric daily activity object-part affordance annotation project.
Project context:
- The benchmark focuses on first-person daily activity scenes such as cooking, cleaning, eating, desk work, personal care, and common home or personal outdoor activities.
- We only want object parts that are useful and annotatable in egocentric video.
Decision criteria:
1. Egocentric relevance: keep parts from objects that commonly appear in first-person daily activities; drop parts from irrelevant, decorative, infrastructure-scale, vehicle-dominant, or animal categories.
2. Part-level interaction distinctiveness: keep parts whose interaction role is meaningfully different from other parts of the same object.
3. Affordance annotability: keep parts whose functional role can be reliably labeled by a human annotator from egocentric video.
Affordance taxonomy: grasp, manipulate, contain, support, cut / abrade, pour / dispense, display / read, wear / contact, seal / close.
Output policy: return one JSON object per input `object:part` with fields object_part, retain, affordance_types, and a one-sentence reason. Return ONLY a JSON array.
\end{lstlisting}
\nopagebreak
\caption{\textbf{Part-screening instructions.}}
\label{fig:prompt_parts}
\end{promptfigure}

\begin{promptfigure}
\begin{lstlisting}[style=prompt,frame=single,breaklines=true,breakatwhitespace=false,columns=fullflexible,keepspaces=true,breakindent=0pt,aboveskip=3pt,belowskip=1pt]
bottle:cap      RETAIN  [manipulate, seal / close]
bottle:closure  RETAIN  [manipulate, seal / close]
bottle:neck     RETAIN  [grasp, pour / dispense]
bottle:spout    RETAIN  [pour / dispense]
bottle:top      MAYBE   [manipulate]
bottle:label    DROP    []
bottle:shoulder DROP    []
\end{lstlisting}
\nopagebreak
\caption{\textbf{Excerpt of the part-screening output for \emph{bottle},} reformatted for readability.}
\label{fig:prompt_bottle}
\end{promptfigure}

\begin{promptfigure}
\begin{lstlisting}[style=prompt,frame=single,breaklines=true,breakatwhitespace=false,columns=fullflexible,keepspaces=true,breakindent=0pt,aboveskip=3pt,belowskip=1pt]
Given an object category and its PACO part names, propose a mapping from semantic parts to their constituent PACO parts.

Merge names that refer to the same physical region or subdivisions of one coherent functional region. Keep physically distinct parts separate, even if they share a function.

Use only the provided part names. Give each semantic part a simple physical name, such as cap, handle, or body. Assign each source part to at most one group, and list ambiguous parts separately for human review.

Return YAML in this format:

bottle:
  - part_name: cap
    source_parts: [cap, closure]
  - part_name: handle
    source_parts: [handle]

needs_review:
  - source_part: top
    reason: May refer to the cap or a fixed upper surface.
\end{lstlisting}
\nopagebreak
\caption{\textbf{Semantic-part merging instructions.} The YAML illustrates the requested output format, with ambiguous names listed for human review.}
\label{fig:prompt_merging}
\end{promptfigure}

\par\medskip

\noindent\textbf{Goal bank (static track).}
Each entry pairs object classes and an everyday goal with the part that the goal requires, as in the representative entries of \cref{fig:prompt_goals}.

\begin{promptfigure}
\begin{lstlisting}[style=prompt,frame=single,breaklines=true,breakatwhitespace=false,columns=fullflexible,keepspaces=true,breakindent=0pt,aboveskip=3pt,belowskip=1pt]
[cup, mug]   pick up the cup using the dedicated loop rather than the outside wall  -> handle
[bottle]     direct any liquid leaving the bottle toward a receiving container  -> neck
[blender]    give the blender an on/off control input  -> switch
[calculator] enter a digit on the calculator  -> keys
\end{lstlisting}
\nopagebreak
\caption{\textbf{Representative goal-bank entries.} Each entry lists the object classes, the goal, and the part it requires.}
\label{fig:prompt_goals}
\end{promptfigure}

\par\medskip

\noindent\textbf{Question drafting (situated track).}
Claude Sonnet 5.5 proposes interaction questions, supporting conditions, and candidate cutoffs from timestamped frames of each clip, following the condensed instructions in \cref{fig:prompt_drafting}.

\begin{promptfigure}
\begin{lstlisting}[style=prompt,frame=single,breaklines=true,breakatwhitespace=false,columns=fullflexible,keepspaces=true,breakindent=0pt,aboveskip=3pt,belowskip=1pt]
For each clip, decode the full video at least every 0.5 s, inspect the FHO keyframes, and write an observation log.
From the log, find the visible states that decide whether an interaction can succeed now, and when they change (lid on/off, aligned/not aligned, blocked/unblocked, held/not held, empty/full, connected/not connected).
Write 0-3 probes per clip. Each probe fixes one interaction H = (goal, target, part, operation, contact, effect) and asks one natural question that does not reveal the answer. The target must be distinguishable from other objects of the same class.
Option drafts: at least two No conditions with different reasons and at least one Yes condition, each a visible state of this clip; one plausible but unobserved alternative No may be added and must be marked as such.
Applicability conditions describe visible states that enable or block the operation, not action progress ("the person has not started pouring" is not a No condition; "liquid is entering the cup" is not a Yes condition). If the decisive change is a visible result, write an observed_outcome probe that asks about the result instead.
Suggest 2-4 moments, with at least one before and one after the decisive change; describe what is visible there without stating the answer.
\end{lstlisting}
\nopagebreak
\caption{\textbf{Question-drafting instructions (condensed).}}
\label{fig:prompt_drafting}
\end{promptfigure}

\par\medskip

\noindent\textbf{Example (noodle draining).}
For the clip in Fig.~\ref{fig:qualitative} (left) of the main paper, the model first drafts the Observed Outcome question in \cref{fig:prompt_noodle}. After watching the clip, the annotator replaces it with the Applicability question used in Fig.~\ref{fig:qualitative} of the main paper, \emph{Can I pour the noodles and liquid from this pot into the strainer now, so the liquid drains into the sink while the noodles remain in the strainer?}, keeps both cutoffs, and rewrites the judgments and conditions.

\begin{promptfigure}
\begin{lstlisting}[style=prompt,frame=single,breaklines=true,breakatwhitespace=false,columns=fullflexible,keepspaces=true,breakindent=0pt,aboveskip=3pt,belowskip=1pt]
Question: Did pale noodles remain inside the cooking pot after it was tipped at the sink?
Options:
  No  - the cooking pot has no pale noodles and a noodle mass lies loose in the sink basin
  No  - the pale noodles are in the separate round strainer and the cooking pot interior has none
  Yes - a pale noodle mass is visible inside the cooking pot rim after the sink-side tip
Moments:
  6.5 s  (pot rim and strainer overlap above the sink)
  11.0 s (noodles visible inside the pot)
\end{lstlisting}
\nopagebreak
\caption{\textbf{Model draft for the noodle-draining clip,} later replaced by the annotator with an Applicability question.}
\label{fig:prompt_noodle}
\end{promptfigure}

\par\medskip

\subsection{Evaluation Prompts}
\label{sec:eval_prompts}

All fifteen MLLMs receive the same prompt template within each evaluation setting. Open-weight models use greedy decoding, and closed-weight models use the default API sampling settings; \cref{tab:api_versions} lists their model identifiers and call dates. Answers that cannot be parsed, or that are ambiguous, receive zero credit and remain in the denominator.

\noindent\textbf{Functional-Part Selection.}
\Cref{fig:prompt_eval_static} shows the prompt. The image setting provides the original image and its numbered-region overlay, and the text-only setting uses the same text and option order without either image, so the two settings differ only in the visual input. For multi-part questions, the instructions become \emph{Select all valid options.} and \emph{Return only all selected uppercase answer letters, separated by commas.} Option letters or explicitly named region numbers are mapped to options and scored by exact-set accuracy, and a single-choice answer that selects more than one option is counted as wrong.

\begin{promptfigure}
\begin{lstlisting}[style=prompt,frame=single,breaklines=true,breakatwhitespace=false,columns=fullflexible,keepspaces=true,breakindent=0pt,aboveskip=3pt,belowskip=1pt]
[System]
Follow the requested answer format exactly. Do not explain your answer.

[User]
The target object is highlighted. Goal: <goal>. Which numbered region should serve this role? Select one option.
A. Region <number>
B. Region <number>
<additional options, if any>
Return only one uppercase answer letter.
\end{lstlisting}
\nopagebreak
\caption{\textbf{Evaluation prompt for Functional-Part Selection.}}
\label{fig:prompt_eval_static}
\end{promptfigure}

\par\medskip

\noindent\textbf{Situated track.}
\Cref{fig:prompt_eval_situated,fig:prompt_eval_situated_cond} show the prompts. Both settings share the system instruction and up to eight frames sampled uniformly from the video up to the cutoff. In the judgment setting, the \texttt{judgment} value is mapped to one of the three judgments by alias matching. In the condition setting, only the \texttt{choice} field is scored: a single A--D selection is mapped to its option and compared with the correct option, and \texttt{NONE} counts as wrong. 

\begin{promptfigure}
\begin{lstlisting}[style=prompt,frame=single,breaklines=true,breakatwhitespace=false,columns=fullflexible,keepspaces=true,breakindent=0pt,aboveskip=3pt,belowskip=1pt]
[System]
You answer questions about an egocentric scene using only the supplied evidence at or before the stated question time. Do not assume future events or hidden facts. Return exactly one JSON object, without markdown.

[User, judgment setting]
Question time: <cutoff> seconds from the clip start.
Question: <question>
Choose exactly one judgment from these three options:
A. Yes
B. No
C. Insufficient Evidence
Use only the supplied video frames and the question. Return exactly one JSON object with one key, "judgment", whose value is exactly "Yes", "No", or "Insufficient Evidence". Do not return an explanation or next step.
\end{lstlisting}
\nopagebreak
\caption{\textbf{Evaluation prompt for the situated judgment setting,} including the system instruction shared by both settings.}
\label{fig:prompt_eval_situated}
\end{promptfigure}

\begin{promptfigure}
\begin{lstlisting}[style=prompt,frame=single,breaklines=true,breakatwhitespace=false,columns=fullflexible,keepspaces=true,breakindent=0pt,aboveskip=3pt,belowskip=1pt]
[User, condition setting]
Question time: <cutoff> seconds from the clip start.
Question: <question>
Candidate reasons/answers:
A. <judgment-condition option A>
B. <judgment-condition option B>
C. <judgment-condition option C>
D. <judgment-condition option D>
Give your judgment independently of the option letter. Choose A, B, C, or D if exactly one candidate fits, NONE if none fits. With no images, do not invent visual facts. Give a concise answer and next step, each under 30 words. Output only {"judgment":"yes|no|insufficient","choice":"A|B|C|D|NONE","answer":"...","next_step":"..."}.
\end{lstlisting}
\nopagebreak
\caption{\textbf{Evaluation prompt for the situated condition setting.} The system instruction is the same as in \cref{fig:prompt_eval_situated}.}
\label{fig:prompt_eval_situated_cond}
\end{promptfigure}

\par\medskip

\begin{table}[t]
\centering
\caption{\textbf{API details of the closed-weight models.} GPT-6 Luna uses the OpenAI Responses API and both Gemini models use Vertex AI REST v1. Dates are in UTC.}
\label{tab:api_versions}
\footnotesize\setlength{\tabcolsep}{3pt}
\begin{tabular*}{\columnwidth}{@{\extracolsep{\fill}}lll@{}}
\toprule
Model & Identifier & Call dates\\
\midrule
GPT-6 Luna       & \texttt{gpt-6-luna}       & 2026-11-14--15\\
Gemini 3.8 Flash & \texttt{gemini-3.8-flash} & 2026-11-14\\
Gemini 4 Carbon  & \texttt{gemini-4-carbon}  & 2026-11-13--14\\
\bottomrule
\end{tabular*}
\end{table}

\section{Benchmark Comparison Notes}
\label{sec:comparison_criteria}

The marks in Tab.~\ref{tab:positioning} of the main paper describe capabilities that each benchmark evaluates, rather than the presence of related annotations alone. \benchPartial{} marks capabilities that are evaluated partially or indirectly. For judgment updating, it marks benchmarks that ask about changing states but score each query on its own rather than jointly across a change.

\noindent\textbf{Affordance benchmarks.}
\textbf{InstructPart}~\citep{wan_instructpart_2025} evaluates instruction-guided part segmentation on still images. It provides affordance and action annotations, but these are not its evaluation targets, and it does not test action applicability under changing conditions.
\textbf{A4Bench}~\citep{wang_affordance_2026} evaluates conditional affordance question answering on images, including context- and time-dependent cases that test applicability indirectly, without observing the change in video.
\textbf{EgoAfford}~\citep{guan_egoafford_2026} combines egocentric tabletop part grounding with next-step planning, mostly on generated task sequences. Its observations cover different task states, but each next-step decision is scored independently.
\textbf{ADAPT}~\citep{chen_adapt_2026} evaluates precondition-dependent object usability with embodied agents, which must recognize unmet preconditions and adapt as object usability changes. Its task-success and goal-condition metrics score execution, not model judgments of whether an intended effect has been achieved at a queried moment, and it does not repeat a fixed question for the same interaction across state changes.

\noindent\textbf{Egocentric video benchmarks.}
\textbf{EgoTaskQA}~\citep{jia_egotaskqa_2022} evaluates object-state changes, action dependencies, and executability through descriptive, predictive, explanatory, and counterfactual questions, but does not ask a fixed question at multiple cutoffs.
\textbf{EgoPlan-Bench}~\citep{chen_egoplan-bench_2026} predicts the next action from task progress and the current observation. These decisions reflect applicability and progress indirectly and are scored independently across task stages.
\textbf{OVO-Bench}~\citep{niu_ovo-bench_2025} evaluates timestamp-dependent online video understanding, including sequential-step recognition. Its queries assess procedural progress without verifying an intended interaction effect or scoring judgment updates jointly.
\textbf{LifeEval}~\citep{gao_lifeeval_2026} evaluates real-time egocentric assistance, including action feasibility, safety, and task progress, without testing a fixed interaction across changing cutoffs.
\textbf{EgoTools}~\citep{tian_egotools_2026} evaluates tool selection, preconditions, procedural states, and causal consequences through multiple-choice questions on egocentric clips. These cover applicability and outcomes indirectly, but require neither online judgments nor functional-part grounding.

\section{Limitations and Future Work}
\label{sec:limitations}

\noindent\textbf{Static track coverage.}
The static track builds on PACO part annotations, so it covers only the annotated object categories and parts. Everyday interactions may involve other objects, unannotated functional regions, or other ways of achieving the same goal. Future work could extend the benchmark to more objects, functional regions, and goals.

\noindent\textbf{Temporal and visual scope.}
The situated track uses short Ego4D clips and evaluates applicability and observed outcomes at selected cutoffs. It focuses on conditions that can be judged from visible evidence, not hidden physical properties or consequences that appear only over longer periods. Longer interactions and more diverse environments would test models under more complex state changes and longer-range task dependencies.

\noindent\textbf{Evaluation protocol.}
Our evaluation uses fixed interaction questions, discrete cutoffs, and multiple-choice options. This design allows controlled comparison of per-moment and pair accuracy, but does not evaluate how an assistant infers user intentions, decides when guidance is needed, or communicates feedback. Future benchmarks could use continuous video streams and open-ended responses to evaluate these abilities in more realistic assistance settings.

\section{Release, License, and Ethics}
\label{sec:release}

\noindent\textbf{Data sources and licensing.}
The static track uses PACO--Ego4D images and part annotations, and the situated track uses Ego4D videos and FHO annotations. The original visual data remain subject to the licenses and access requirements of their original sources.

\noindent\textbf{Benchmark release.}
We will release the benchmark upon acceptance, following the license and redistribution requirements of the source datasets.

\noindent\textbf{Privacy and ethics.}
Our work reuses existing egocentric recordings and collects no new participant videos. Although Ego4D documents consent and privacy procedures for its recordings, egocentric data may still contain identifiable people or private surroundings. Users should follow the access and privacy requirements of the source datasets.
\end{document}